\documentclass{article}

\usepackage[preprint]{neurips_2026}

\usepackage[utf8]{inputenc}
\usepackage[T1]{fontenc}
\usepackage{hyperref}
\usepackage{url}
\usepackage{booktabs}
\usepackage{tabularx}
\usepackage{makecell}
\usepackage{amsmath}
\usepackage{amssymb}
\usepackage{microtype}
\usepackage[table]{xcolor}
\usepackage{graphicx}
\usepackage{wrapfig}
\usepackage{placeins}
\usepackage{float}
\usepackage{multirow}

\title{NativeTouch: Native Tactile Alignment with the MLLM Hierarchical Perceptual Interface}

\author{
  Yang Liu\textsuperscript{1}\\
  \texttt{yang.liu@ieee.org}
  \And
  Haiwei Dong\textsuperscript{1,2}\\
  \texttt{haiwei.dong@ieee.org}
  \And
  Abdulmotaleb El Saddik\textsuperscript{1}\\
  \texttt{elsaddik@uottawa.ca}
  \AND
  \normalfont\textsuperscript{1}University of Ottawa\quad\textsuperscript{2}Dayan Technologies
}

\begin{document}

\setlength{\textfloatsep}{10pt plus 2pt minus 2pt}
\setlength{\floatsep}{10pt plus 2pt minus 2pt}
\setlength{\intextsep}{10pt plus 2pt minus 2pt}
\setlength{\abovedisplayskip}{5pt plus 2pt minus 1pt}
\setlength{\belowdisplayskip}{5pt plus 2pt minus 1pt}
\renewcommand{\topfraction}{0.92}
\renewcommand{\bottomfraction}{0.85}
\renewcommand{\textfraction}{0.07}
\renewcommand{\floatpagefraction}{0.75}

\maketitle

\begin{abstract}
Foundation models are moving from interpreting observations toward supporting embodied interaction, making physical understanding an increasingly important capability. In this setting, tactile sensing provides physical agents with direct evidence of how objects respond to contact. Existing tactile language models typically align tactile features with an external vision and language space before passing them to a text LLM through a prefix or adapter. However, this endpoint design does not match the hierarchical perceptual interface now shipped by multimodal LLMs (MLLMs) built on DeepStack, including the Qwen3-VL family and Cosmos~3, which condition language generation jointly on final visual tokens and intermediate readouts. To address this gap, we introduce NativeTouch, which co-designs tactile alignment with the downstream interface of such an MLLM. It aligns a tactile encoder with the intermediate and final visual readouts consumed by the MLLM, then delivers tactile features through dedicated native tokens and DeepStack without another large projector. On a tactile understanding benchmark with examples from HCT and SSVTP, the NativeTouch-Nano and NativeTouch-Super versions achieve relative gains over TVL of 65.12\% and 62.15\% in CKA, 5.59\% and 6.23\% in tactile-vision Top 1 retrieval, and 9.21\% and 6.93\% in judge score.
\end{abstract}

\section{Introduction}
\label{sec:intro}

As foundation models move toward embodied interaction~\citep{nvidia2025cosmos,black2024pi0,bjorck2025groot}, physical understanding becomes increasingly important~\citep{assran2025vjepa2,zhao2025curious}. An agent deciding how to press, slide, or grasp an object can benefit from knowing its compliance, texture, contact geometry, and grip stability~\citep{niu2026trex}. In recent works, Vision-language models estimate these properties from appearance~\citep{bear2021physion,chow2025physbench,cai2025phygdpo}, but visual cues can be ambiguous~\citep{feng2022probdet}. Similar-looking objects may respond differently to contact, while visually different surfaces may respond similarly~\citep{yang2022touchandgo}. Tactile sensing captures these local responses and can complement vision with contact evidence~\citep{liu2025hapticrec} for physical understanding and decision-making~\citep{zhou2024humanreward}.

\begin{figure}[t]
    \centering
    \includegraphics[width=\linewidth]{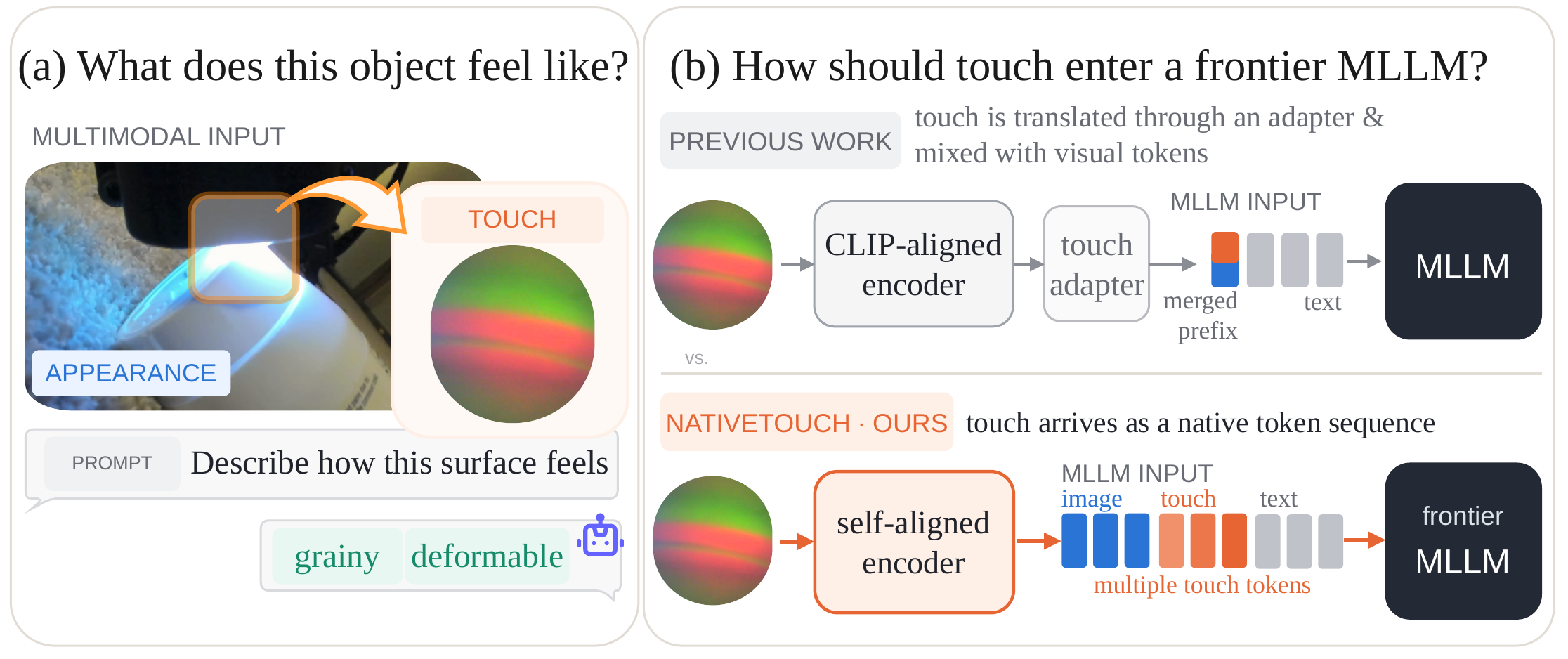}
    \vspace{-20pt}
    \caption{\textbf{A native tactile interface for hierarchical MLLMs.} (a) Given an image, tactile input, and an instruction, the model describes properties that may not be clear from the image alone. (b) A representative prior interface passes an externally aligned tactile feature through an adapter and merges it into a prefix. NativeTouch instead preserves tactile input as a dedicated token sequence alongside image and text.}
    
    \label{fig:task-overview}
\end{figure}

Existing tactile language models align tactile features outside the target text LLM and then adapt them at its input boundary. TVL aligns tactile features with the OpenCLIP image and text space, averages the tactile and visual features, and projects the result into LLaMA~2 as a single multimodal token~\citep{fu2024tvl,radford2021clip,touvron2023llama2}. OctoPI projects CLIP based tactile patch features into Vicuna, while SToLa passes features from a tactile encoder aligned with language through a touch language adapter and applies a modality aware mixture of experts within Vicuna~\citep{yu2024octopi,cheng2026stola}. In contrast, many current MLLMs process vision through native token sequences and features from multiple encoder depths. DeepStack introduced this design by injecting visual tokens from several encoder depths into successive language model layers~\citep{meng2024deepstack}. Qwen3 and Cosmos~3 adopt this interface, placing the final visual features in a marked prompt span and delivering earlier features through DeepStack~\citep{qwen2025qwen3vl,qwen2026qwen35,nvidia2026cosmos3}. Alignment with an external final representation does not train the tactile encoder to match this hierarchy. Figure~\ref{fig:task-overview} shows the resulting gap between adapting tactile features at the input boundary and representing touch through the native perceptual interface of the MLLM.

To address this gap, we introduce \textbf{NativeTouch}, which jointly adapts tactile representations and their delivery to the MLLM. NativeTouch aligns a tactile encoder with the intermediate and final visual features used by the MLLM. It supplies the final features as a dedicated tactile token sequence and the intermediate features through DeepStack, avoiding another large projector. On the shared HCT and SSVTP test set, the Nano version achieves a CKA of 0.890, compared with 0.599 for output only native alignment on the same backbone and 0.539 for TVL without sacrificing tactile-vision retrieval metrics. The Nano and Super versions improve judge scores over TVL by 0.28 and 0.21 points on the 1 to 10 scale, corresponding to relative gains of 9.21\% and 6.93\%. In controlled comparisons on the same backbone, they improve over unaligned tactile encoders by 5.27\% and 3.55\%, and over output only native alignment by 5.02\% and 3.88\%.

This work makes two contributions.
\begin{enumerate}
    \item \textbf{NativeTouch.} We introduce a method that adapts tactile features to the perceptual hierarchy of an MLLM. NativeTouch aligns the tactile encoder with the intermediate and final visual features used by the model, then delivers them through a dedicated tactile sequence and DeepStack. All feature depths follow the existing backbone design.

    \item \textbf{A controlled study of tactile integration.} We compare alignment targets, supervision depths, tactile interfaces, input conditions, and two model scales. Within the tested configurations, native hierarchical alignment combined with native tactile tokens achieves the highest tactile understanding scores on both scales. Input ablations and failure analysis further separate access to tactile features from their effective use in generation.
\end{enumerate}

\section{Method}
\label{sec:method}

\begin{figure}[t]
    \centering
    \includegraphics[width=\linewidth]{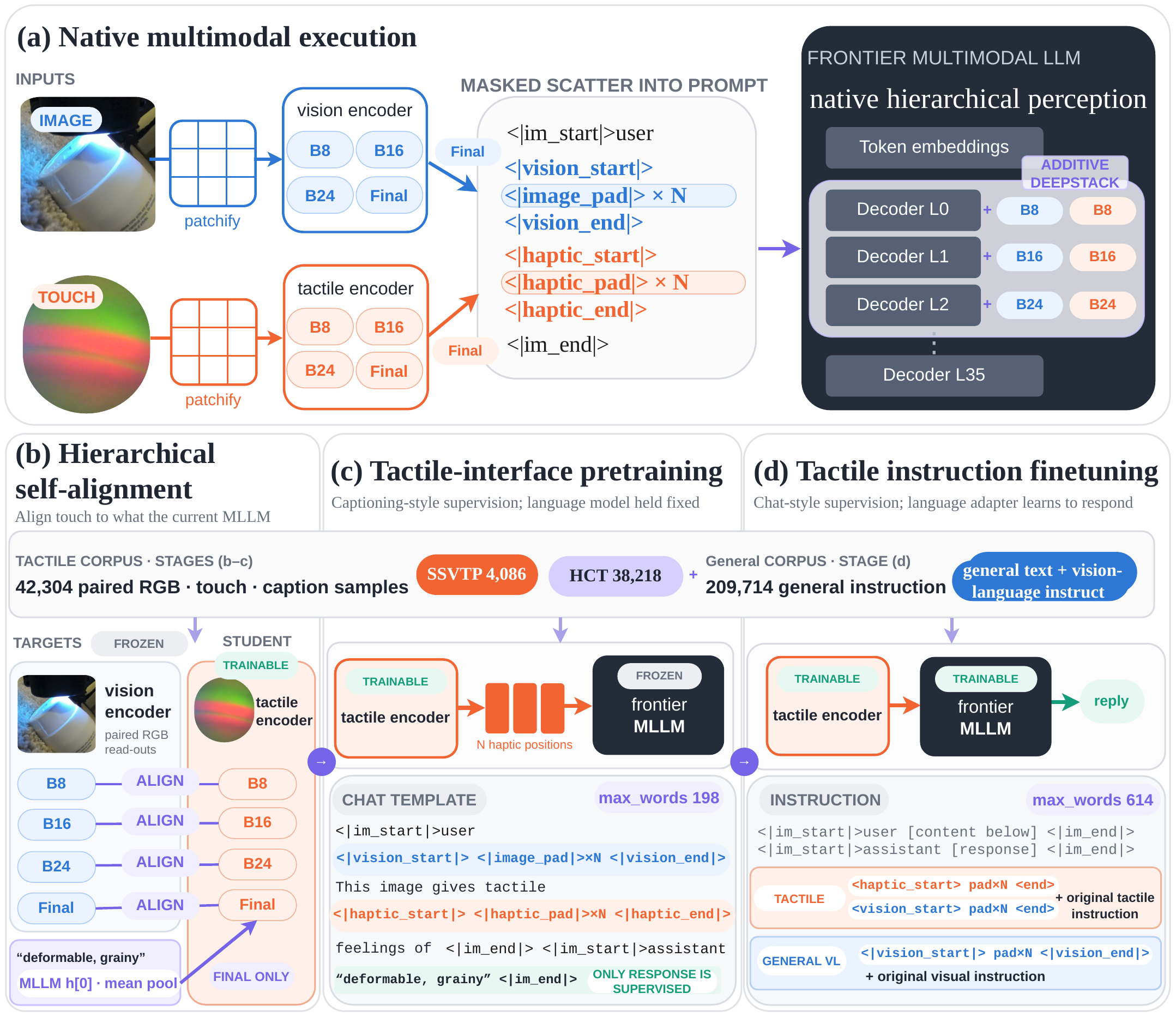}
    \vspace{-20pt}
    \caption{\textbf{NativeTouch execution and training.} (a) Image and tactile frames are
    patchified into separate token sequences whose final readouts occupy marked spans in the
    native chat prompt. (b) A tactile student is aligned to the frozen vision hierarchy at the
    three intermediate readouts and final merger output. The final output is also potentially aligned to the
    MLLM caption representation. (c) Captioning pretraining updates the tactile interface with
    the language model fixed. (d) Instruction tuning jointly adapts the tactile path and selected
    language model parameters.}
    \label{fig:training-overview}
\end{figure}

NativeTouch replaces the conventional tactile adapter with a native perceptual interface and trains the tactile path to use this interface. Figure~\ref{fig:training-overview}(a) shows how the interface works. Instead of compressing a tactile frame into a single projected prefix token, NativeTouch places a dedicated tactile sequence directly in reserved prompt positions. Panels (b) to (d) show how the sequence is learned. Hierarchical alignment brings tactile representations into the MLLM's native visual space. Interface pretraining enables the sequence to condition the frozen language model. Instruction tuning then teaches the model to use the sequence when generating a response. We begin by defining the interface.

\begin{figure}[t]
    \centering
    \includegraphics[width=\linewidth]{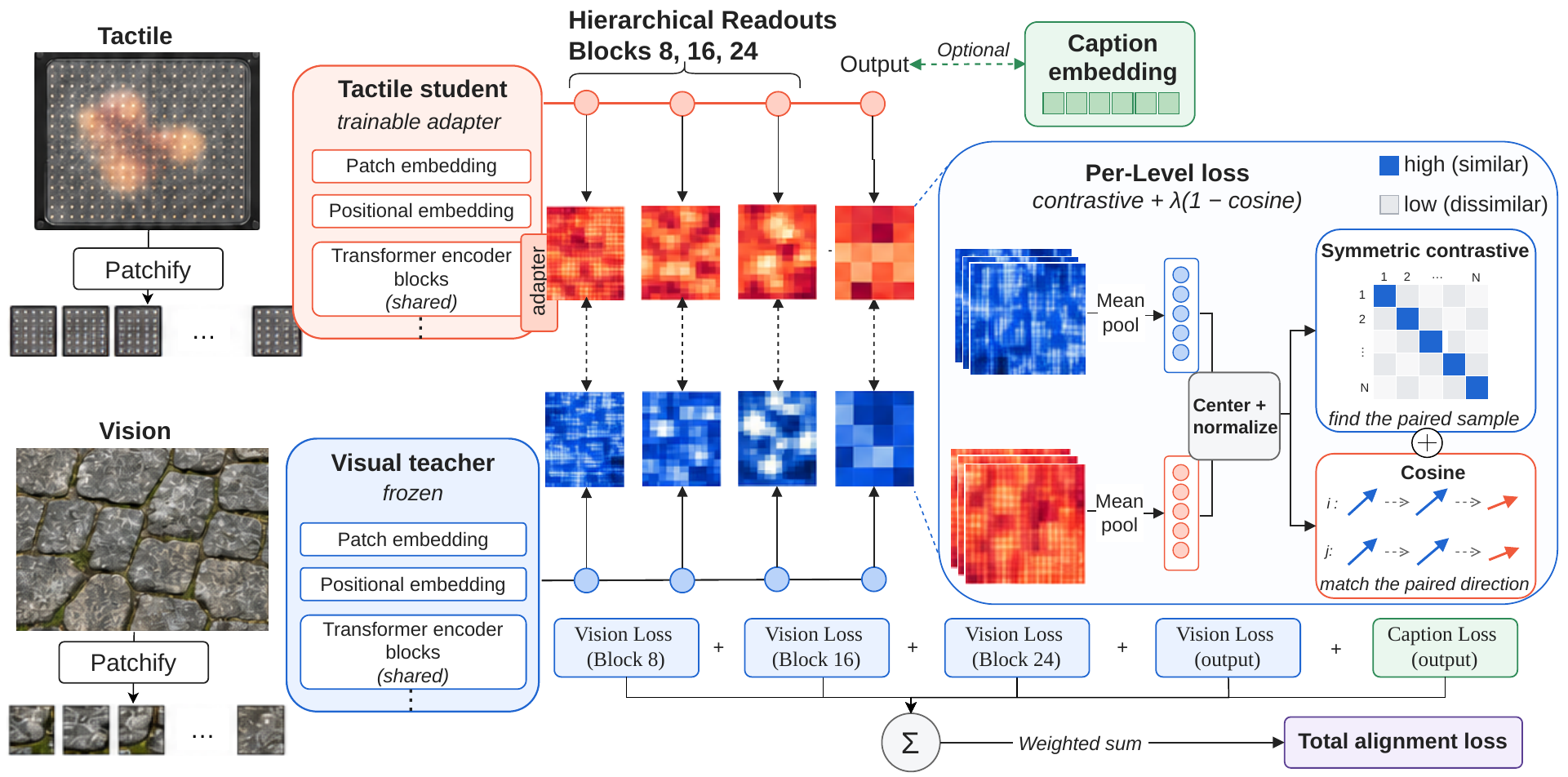}
    \vspace{-20pt}
    \caption{\textbf{Native hierarchical alignment.}
A trainable tactile student matches a frozen visual teacher at three intermediate feature levels and the final output. Each tactile and visual feature pair uses contrastive and cosine losses. An optional caption loss also aligns the final tactile output with the caption embedding. The intermediate levels follow the existing DeepStack indices of the backbone.}
    \label{fig:native-hierarchical-alignment}
\end{figure}

\subsection{Native Tactile Interface}
\label{sec:native-interface}

NativeTouch presents tactile evidence through the token interface used for native visual input. As shown in Figure~\ref{fig:training-overview}(a), following the sequence interface used by a hierarchical MLLM for visual input, NativeTouch keeps the final tactile representation as a dedicated sequence instead of compressing it with a large projector. Let $x^t$ denote a tactile frame, $x^v$ its paired visual observation, and $y$ a textual description or response. The vision encoder converts $x^v$ into patch features, merges neighboring patches, and produces $R^v_o(x^v)\in\mathbb{R}^{N\times d}$, where $N$ is the sequence length and $d$ is the language model width. The encoder also provides intermediate features $R^v_\ell(x^v)$ for hierarchical visual processing. In Cosmos~3, the model used in our experiments, these features are taken after vision blocks $8$, $16$, and $24$. The symbol $o$ denotes the final merger output~\citep{nvidia2026cosmos3}.

NativeTouch builds the tactile encoder $E_t$ from the same vision architecture. For a tactile frame $x^t$, patchification and merging produce $R^t_o(x^t)\in\mathbb{R}^{N\times d}$ with the same token geometry as the visual sequence. We insert this sequence into the following tactile span in the native chat prompt
\[
\langle \mathrm{|haptic\_start|}\rangle,
\underbrace{\langle \mathrm{|haptic\_pad|}\rangle,\ldots,
\langle \mathrm{|haptic\_pad|}\rangle}_{N\ \mathrm{positions}},
\langle \mathrm{|haptic\_end|}\rangle.
\]
Before the forward pass, the $N$ vectors in $R^t_o(x^t)$ replace the $N$ pad embeddings one to one. Each vector has width $d$ and is trained to match the representation accepted at perceptual token positions. NativeTouch can therefore insert the sequence directly without a large tactile projector. Only the start and end markers use learned embeddings. The visual and tactile sequences occupy separate spans, allowing attention to access them independently. The value of $N$ depends on the input resolution and merger geometry. A $224\times224$ input produces 49 tactile positions. The intermediate tactile features form the alignment hierarchy described next, while the final merger output fills the tactile span.

\subsection{Native Hierarchical Self-Alignment}
\label{sec:self-alignment}

NativeTouch first aligns the tactile encoder with the native MLLM space before training the model to use tactile input. As shown in Figure~\ref{fig:training-overview}(b), paired tactile and visual inputs are aligned at three intermediate features and the final merger output. The final output is also potentially aligned with the caption representation. NativeTouch performs this training directly in the MLLM space rather than an external space such as CLIP. Figure~\ref{fig:native-hierarchical-alignment} traces the alignment process from paired inputs to the total loss. The objective combines visual alignment across four feature levels with optional caption alignment at the final output.

For visual alignment, paired visual and tactile frames pass through two copies of the same vision encoder. The blue visual teacher shown in Figure~\ref{fig:native-hierarchical-alignment} is frozen, while the orange tactile student remains trainable. We denote the four aligned levels by $\mathcal{L}=\{8,16,24,o\}$, where $8$, $16$, and $24$ indicate features after the corresponding vision blocks and $o$ denotes the final output. After taking the mean pooling of each feature map, we write the tactile and visual representations for sample $i$ as
\[
\begin{aligned}
t_i^\ell&=\operatorname{pool}\!\left(R^t_\ell(x_i^t)\right),
v_i^\ell&=\operatorname{pool}\!\left(R^v_\ell(x_i^v)\right).
\end{aligned}
\]
Optional caption alignment appears as the green branch in Figure~\ref{fig:native-hierarchical-alignment}. It forms the language target $c_i$ by averaging the MLLM's text token embeddings of a bare caption. This target applies only to the final output because the final visual features replace token embeddings before the decoder. Intermediate features instead enter as additive visual signals, so they are not aligned with $c_i$.

Each aligned level uses the same objective, which combines the contrastive loss and cosine loss shown by the blue and orange branches in per-level loss region in Figure~\ref{fig:native-hierarchical-alignment}. For two normalized batches $A=\{a_i\}_{i=1}^{B}$ and $Z=\{z_i\}_{i=1}^{B}$, the contrastive loss distinguishes each matched pair from other samples, while the cosine loss matches the direction of the paired representations. We formalize the contrastive loss based on InfoNCE as
\[
\mathcal{C}(A,Z)=-\frac{1}{2B}\sum_{i=1}^{B}\bigg(
\log\frac{\exp(a_i^\top z_i/\tau)}{\sum_j\exp(a_i^\top z_j/\tau)}
+\log\frac{\exp(z_i^\top a_i/\tau)}{\sum_j\exp(z_i^\top a_j/\tau)}\bigg),
\]
Here, $\tau$ is a learned temperature. Adding the cosine term gives the alignment loss for each level
\[
\mathcal{M}(A,Z)=\mathcal{C}(A,Z)+\lambda
\left(1-\frac{1}{B}\sum_i a_i^\top z_i\right).
\]
Let $T_\ell=\{t_i^\ell\}_{i=1}^{B}$, $V_\ell=\{v_i^\ell\}_{i=1}^{B}$, and $C=\{c_i\}_{i=1}^{B}$. The total loss shown in the figure is
\[
\mathcal{L}_{\mathrm{align}}=
\frac{1}{\sum_{\ell}w_\ell + w_o^{C}}\left[
\sum_{\ell\in\mathcal{L}\setminus\{o\}}w_\ell\mathcal{M}(T_\ell,V_\ell) + w_o\mathcal{M}(T_o,V_o) + w_o^{C}\mathcal{M}(T_o,C).
\right]\]
For the final NativeTouch models, we set $w_o=1$, $w_8=w_{16}=w_{24}=0.3$, and $w_o^{C}=0$ following Section~\ref{sec:design-constants}. The zero caption weight removes text alignment. The aligned tactile encoder then initializes the tactile path for interface pretraining in Figure~\ref{fig:training-overview}(c).

\subsection{Tactile Interface Pretraining}
\label{sec:interface-pretraining}

Hierarchical alignment places the tactile encoder in the native perceptual space, but the resulting sequence must still be adapted to condition the frozen language model. As shown in Figure~\ref{fig:training-overview}(c), a fixed captioning prompt uses the native chat template with separate visual and tactile spans. The model generates a tactile description, and the causal language loss is applied only to the response tokens. We update the tactile encoder and two tactile boundary embeddings while keeping the rest of the language model fixed.

\subsection{Tactile Instruction Tuning}
\label{sec:instruction-tuning}

Captioning pretraining calibrates the tactile interface with one fixed prompt, while instruction tuning teaches the model to respond to diverse instructions. As shown in Figure~\ref{fig:training-overview}(d), we replace the fixed prompt with each example's instruction and update the tactile adaptation path and selected language model parameters. The interface is initialized from the preceding stage, and the causal language loss remains applied only to response tokens. To limit forgetting, we interleave tactile examples with general language and vision language instruction examples. The tactile boundary embeddings remain fixed. Our implementation updates Low Rank Adapters (LoRA) and norm weights in the language model, but the formulation does not depend on this choice.

\section{Experiments}
\label{sec:experiments}

\begin{table}[b]
    \centering
    \caption{\textbf{Tactile encoder alignment evaluation.}
    We compare released tactile encoders with controlled CLIP and native alignment variants. Tactile--text uses a matched
    median threshold within each evaluation space
    (Appendix~\ref{sec:metrics}), while tactile--vision uses exact paired retrieval. Bold and
    underlined values mark the best and second-best tactile results within each group.} 
    \label{tab:encoder-results}
    \vspace{-3pt}
    \scriptsize
    \setlength{\tabcolsep}{3pt}
    \renewcommand{\arraystretch}{1.08}
    \resizebox{\linewidth}{!}{\begin{tabular}{@{}llllrrrrrrr@{}}
        \toprule
        \textbf{Tactile encoder} & \textbf{Alignment target} & \textbf{Supervision} &
        \textbf{Evaluation space} &
        \multicolumn{2}{c}{\textbf{Tactile--Text}} &
        \multicolumn{3}{c}{\textbf{Tactile--Vision}} &
        \multicolumn{2}{c}{\textbf{Vision--Text}} \\
        \cmidrule(lr){5-6}\cmidrule(lr){7-9}\cmidrule(l){10-11}
        & & & & \textbf{Top-1} & \textbf{Top-5} & \textbf{Top-1} & \textbf{Top-5} &
        \textbf{CKA} & \textbf{Top-1} & \textbf{Top-5} \\
        \midrule
        TVL~\citep{fu2024tvl} & CLIP-L/14 & Output & CLIP-L/14 &
        \textbf{66.92} & \underline{90.17} & \textbf{77.86} & \textbf{94.28} &
        \textbf{0.539} & 60.32 & 92.66 \\
        UniTouch~\citep{yang2024unitouch} & ImageBind & Output & ImageBind &
        54.35 & 88.43 & 0.37 & 1.00 & 0.356 & 60.45 & 93.53 \\
        AnyTouch~\citep{feng2025anytouch} & CLIP-L/14 & Output & CLIP-L/14 &
        \underline{58.46} & \textbf{91.92} & \underline{2.36} & \underline{7.34} &
        \underline{0.430} & 60.32 & 92.66 \\
        AnyTouch~2~\citep{feng2026anytouch2} & CLIP-B/16 & Output & CLIP-B/16 &
        56.72 & 89.80 & 0.50 & 1.74 & 0.376 & 57.71 & 89.55 \\
        OctoPI~\citep{yu2024octopi} & OpenAI CLIP & Output & OpenAI CLIP &
        40.17 & 82.71 & 0.25 & 1.24 & 0.260 & 54.35 & 90.05 \\
        OctoPI-1.5~\citep{yu2025octopi15} & OpenAI CLIP & Output & OpenAI CLIP &
        30.85 & 69.40 & 0.50 & 1.12 & 0.279 & 54.35 & 90.05 \\
        \midrule
        Cosmos3-Nano, frozen (N0) & None & None & Cosmos3-Nano &
        48.38 & 81.34 & 0.37 & 1.24 & 0.349 & 62.94 & 83.08 \\
        Cosmos3-Nano (N1) & CLIP-L/14 & Output & CLIP-L/14 &
        \textbf{68.66} & \textbf{93.03} & 81.09 & \textbf{98.51} & 0.516 & --- & --- \\
        & & & Cosmos3-Nano &
        41.54 & 77.86 & 1.00 & 3.61 & 0.511 & 62.94 & 83.08 \\
        Cosmos3-Nano (N2) & CLIP-L/14 & Hierarchy & CLIP-L/14 &
        \underline{67.79} & \underline{92.16} & \textbf{82.46} & \underline{98.01} & 0.522 & --- & --- \\
        & & & Cosmos3-Nano &
        31.09 & 75.12 & 0.62 & 2.99 & 0.525 & 62.94 & 83.08 \\
        Cosmos3-Nano (N3) & Cosmos3-Nano & Output & Cosmos3-Nano &
        45.27 & 85.95 & 54.23 & 81.72 & \underline{0.599} & 62.94 & 83.08 \\
        \rowcolor{gray!10}
        \textbf{NativeTouch-Nano (N4)} & \textbf{Cosmos3-Nano} & \textbf{Hierarchy} & \textbf{Cosmos3-Nano} &
        58.46 & 82.46 & \underline{82.21} & 97.64 & \textbf{0.890} & 62.94 & 83.08 \\
        \midrule
        Cosmos3-Super, frozen (S0) & None & None & Cosmos3-Super &
        59.45 & 78.61 & 0.12 & 1.87 & 0.373 & 61.82 & 81.34 \\
        Cosmos3-Super (S1) & CLIP-L/14 & Output & CLIP-L/14 &
        \underline{69.03} & \underline{92.54} & 81.34 & \underline{98.01} & 0.512 & --- & --- \\
        & & & Cosmos3-Super &
        26.49 & 61.07 & 1.00 & 5.72 & 0.505 & 61.82 & 81.34 \\
        Cosmos3-Super (S2) & CLIP-L/14 & Hierarchy & CLIP-L/14 &
        \textbf{71.27} & \textbf{92.91} & \underline{82.09} & \textbf{98.88} & 0.530 & --- & --- \\
        & & & Cosmos3-Super &
        13.56 & 63.06 & 0.87 & 3.36 & 0.525 & 61.82 & 81.34 \\
        Cosmos3-Super (S3) & Cosmos3-Super & Output & Cosmos3-Super &
        44.15 & 79.23 & 52.36 & 79.10 & \underline{0.609} & 61.82 & 81.34 \\
        \rowcolor{gray!10}
        \textbf{NativeTouch-Super (S4)} & \textbf{Cosmos3-Super} & \textbf{Hierarchy} & \textbf{Cosmos3-Super} &
        64.55 & 82.09 & \textbf{82.71} & 96.77 & \textbf{0.874} & 61.82 & 81.34 \\
        \bottomrule
    \end{tabular}}
\end{table}

NativeTouch makes two connected claims. First, hierarchical alignment should make tactile features compatible with the representations used by the MLLM. Second, the native tactile interface should enable the MLLM to use those features in language generation. We test these claims in order by evaluating representation compatibility and tactile understanding. Ablations then compare alignment and interface choices and measure how tactile input affects responses.

\paragraph{Data and training.}
The encoder and MLLM experiments use the same tactile training and evaluation splits. All three training stages use 42,304 paired tactile examples, including 4,086 from SSVTP and 38,218 from HCT~\citep{kerr2023ssvtp,fu2024tvl}. Fine tuning also uses 52,002 Alpaca-GPT4 examples and 157,712 LLaVA-Instruct examples~\citep{peng2023instruction,liu2023llava}. The pooled prefix reference alone uses 595,375 CC3M examples~\citep{sharma2018conceptual}.  Both encoder alignment and generation are evaluated on the same 402 examples of TVL's released test split, comprising 46 SSVTP and 356 HCT examples. Table~\ref{tab:data-scope} in Appendix~\ref{sec:data-scope} summarizes the data used at each stage. Appendix~\ref{sec:implementation} provides implementation details, while the metrics used in this paper are defined in Appendix~\ref{sec:metrics}. We conduct all experiments with Cosmos3 Nano and Cosmos3 Super~\citep{nvidia2026cosmos3}. For every training stage, we use the final checkpoint without further selection. We will release the training code, configurations, and checkpoints to support reproducibility.

\subsection{Results}
\label{sec:main-results}

\paragraph{Tactile encoder alignment.}
Before evaluating language generation, we examine how the alignment target and supervision depth affect tactile representations. For each Cosmos3 backbone, we train four controlled variants that combine two alignment targets with two supervision settings. The targets are CLIP and the frozen Cosmos3 visual representations. Supervision is applied either to the final output alone or to the final output together with hierarchy blocks 8, 16, and 24. We compare these variants with six released tactile encoders using the same 402 paired test examples summarized in Table~\ref{tab:encoder-results}. Table~\ref{tab:encoder-results} labels the frozen initialization and four trained variants as N0 through N4 for Nano and S0 through S4 for Super. We report tactile to text and tactile to vision retrieval in each evaluation space. We also report linear CKA to measure the shared geometry of paired tactile and visual representations~\citep{kornblith2019cka}.

\begin{table}
    \centering
    \caption{\textbf{Tactile understanding evaluation.}
    We compare released tactile language models with pooled, projected, and native tactile interfaces.
    The prior only control emits \emph{smooth, reflective, hard, cool, sleek} without a model or input.
    Pretraining and SFT perplexity are comparable within a phase, not across phases. Lower perplexity and higher judge score are better. Within each row block, bold and underline mark the best
    and second-best value in each column.}
    \label{tab:mllm-results}
    \vspace{-3pt}
    \scriptsize
    \setlength{\tabcolsep}{3pt}
    \renewcommand{\arraystretch}{1.10}
    \resizebox{\linewidth}{!}{\begin{tabular}{@{}lllrrrrr@{}}
        \toprule
        \textbf{System} & \textbf{MLLM interface} & \textbf{Trainable tactile module} &
        \multicolumn{2}{c}{\textbf{PPL $\downarrow$}} &
        \multicolumn{3}{c}{\textbf{Judge $\uparrow$}} \\
        \cmidrule(lr){4-5}\cmidrule(l){6-8}
        & & & \textbf{Pretrain} & \textbf{SFT} & \textbf{All} & \textbf{HCT} & \textbf{SSVTP} \\
        \midrule
        \textit{Prior only control} & None & None &
        --- & --- & 2.1965 & 2.2416 & 1.8478 \\
        \textit{Raw Cosmos3-Nano} & Vision only & None &
        --- & --- & 2.3060 & 2.2949 & 2.3913 \\
        \textit{Raw Cosmos3-Super} & Vision only & None &
        --- & --- & 1.9055 & 1.8792 & 2.1087 \\
        \midrule
        TVL~\citep{fu2024tvl} & Pooled prefix & Learned projector &
        --- & --- & \textbf{3.0498} & \textbf{2.8483} & \textbf{4.6087} \\
        UniTouch 7B~\citep{yang2024unitouch} & LLaMA-Adapter prefix & Released adapter &
        --- & --- & 1.7985 & 1.7865 & 1.8913 \\
        OctoPI 7B~\citep{yu2024octopi} & Projected tactile sequence & Learned projector &
        --- & --- & 2.2313 & 2.2528 & 2.0652 \\
        OctoPI 13B~\citep{yu2024octopi} & Projected tactile sequence & Learned projector &
        --- & --- & 2.2836 & 2.3034 & 2.1304 \\
        OctoPI-1.5 7B~\citep{yu2025octopi15} & Projected tactile sequence & Projector + tactile adapter &
        --- & --- & \underline{2.6194} & \underline{2.6629} & \underline{2.2826} \\
        \midrule
        Cosmos3-Nano & Pooled prefix & Projector &
        89.50 & 69.87 & 3.1891 & 2.9579 & \underline{4.9783} \\
        Cosmos3-Nano & Projected tactile sequence & Projector &
        36.54 & 67.97 & 3.0149 & 2.8820 & 4.0435 \\
        Cosmos3-Nano & Native tactile sequence & None &
        \underline{23.20} & \textbf{45.04} & \underline{3.2015} & \underline{3.0084} & 4.6957 \\
        \rowcolor{gray!10}
        \textbf{NativeTouch-Nano} & \textbf{Native tactile sequence} & \textbf{Encoder adapter} &
        \textbf{12.52} & \underline{46.10} & \textbf{3.3308} & \textbf{3.0955} & \textbf{5.1522} \\
        \midrule
        Cosmos3-Super & Pooled prefix & Projector &
        48.14 & \underline{46.23} & 3.0896 & 2.8989 & 4.5652 \\
        Cosmos3-Super & Projected tactile sequence & Projector &
        18.52 & 48.68 & 3.1144 & 2.9551 & 4.3478 \\
        Cosmos3-Super & Native tactile sequence & None &
        \underline{16.16} & 46.49 & \underline{3.1940} & \underline{2.9747} & \underline{4.8913} \\
        \rowcolor{gray!10}
        \textbf{NativeTouch-Super} & \textbf{Native tactile sequence} & \textbf{Encoder adapter} &
        \textbf{11.73} & \textbf{42.03} & \textbf{3.2612} & \textbf{3.0225} & \textbf{5.1087} \\
        \bottomrule
    \end{tabular}}
\end{table}

Table~\ref{tab:encoder-results} shows that Native hierarchical alignment performs best in the native Cosmos3 space on both backbones. Its final tactile to vision Top 1 reaches 82.21\% on Nano and 82.71\% on Super, which is numerically similar to the 82.09\% to 82.46\% achieved by CLIP aligned variants in CLIP space. CLIP retrieval is expected to be strong because CLIP is trained with a contrastive objective, while Cosmos3 is not trained as a global retrieval model. Despite this difference, native hierarchical alignment reaches much higher CKA values of 0.890 and 0.874, compared with 0.525 and 0.530 for the strongest CLIP aligned variants. Appendix Table~\ref{tab:hierarchical-readout-ablation} further shows that it improves every layer used by DeepStack. Across blocks 8, 16, and 24, tactile to vision Top 1 ranges from 37.31\% to 78.86\%, while CKA ranges from 0.478 to 0.829. These results show that hierarchical supervision preserves tactile and visual structure throughout the Cosmos3 hierarchy.

\paragraph{Tactile understanding.}
We next test whether encoder alignment improves tactile conditioned generation. Table~\ref{tab:mllm-results} compares five released configurations from TVL, UniTouch, OctoPI, and OctoPI-1.5~\citep{fu2024tvl,yang2024unitouch,yu2024octopi,yu2025octopi15}. The table also includes a prior only control that uses the fixed response \emph{smooth, reflective, hard, cool, sleek} without a model or input. This response frequently appears in the failure analysis in Section~\ref{sec:example-level-modality-outcomes}. For each Cosmos3 backbone, we compare four configurations which are a pooled prefix with projected tactile features, a projected tactile sequence, a native tactile sequence with a frozen encoder, and a native tactile sequence with a LoRA adapted encoder. All the tactile encoder in this test are initialed by aligned N4 for Nano and S4 for super. All model systems are evaluated on the same 402 tactile conditioned generation tasks with tactile and visual inputs. We report teacher forced label perplexity and response scores assigned by GPT-5.4-Nano from 1 to 10 using the rubric in Appendix~\ref{sec:judge-rubric}.

NativeTouch achieves the highest judge score in Table~\ref{tab:mllm-results} on both Nano and Super. Its scores of 3.3308 and 3.2612 exceed TVL by 0.2810 and 0.2114, with higher scores on both HCT and SSVTP. The prior only control scores 2.1965 without a model or input, which is higher than UniTouch and on par with OctoPi 7B and 13B models. The matched Cosmos3 comparisons show two clear improvements. With the encoder frozen, replacing the learned projection with direct insertion raises the score by 0.1866 on Nano and 0.0796 on Super. Adapting the encoder adds another 0.1293 and 0.0672. For the aligned N4 and S4 tactile encoders, the strongest tactile understanding therefore comes from preserving the native token and DeepStack path while allowing the encoder to adapt. 

\subsection{Ablation Studies}
\label{sec:ablations-analysis}

\paragraph{Is NativeTouch the best interface for tactile understanding in a hierarchical MLLM?}
Within the tested configurations, NativeTouch achieves the highest score on both backbones. Native hierarchical alignment with an adapted native tactile sequence reaches 3.3308 on Nano and 3.2612 on Super. Compared with the unaligned N0 and S0 encoders, N4 and S4 improve by 0.1666 and 0.1119. Compared with output only native alignment in N3 and S3, they improve by 0.1592 and 0.1219. These latter gains combine hierarchical supervision with DeepStack delivery, and their separate contributions are examined using the daggered rows in Table~\ref{tab:ablation-map} and the DeepStack controls in Table~\ref{tab:deepstack-2x2}. CLIP output aligned encoders remain competitive with projected tactile sequences at 3.1915 and 3.2015, but adding hierarchical CLIP supervision lowers the scores to 3.0920 and 3.1418. The results therefore favor a continuous native path that combines hierarchical alignment, DeepStack, native tactile input, and encoder adaptation.

\definecolor{NanoHigh}{RGB}{198,239,206}
\definecolor{SuperHigh}{RGB}{189,215,238}
\definecolor{GainGreen}{RGB}{0,130,70}
\definecolor{LossRed}{RGB}{205,45,55}
\newcommand{\dgr}[1]{\scalebox{0.72}{\tiny\color{GainGreen}($+#1$)}}
\newcommand{\drd}[1]{\scalebox{0.72}{\tiny\color{LossRed}($-#1$)}}
\begin{table}[b]
    \centering
    \caption{
    \textbf{Judge scores by encoder alignment and MLLM interface.}
Encoder indices follow Table~\ref{tab:encoder-results}. Index 0 is the frozen visual initialization, indices 1 and 2 use output only and hierarchical CLIP alignment, and indices 3 and 4 use output only and hierarchical native alignment. Each cell reports the judge score across all test examples after instruction tuning.}
    
    \label{tab:ablation-map}
    \vspace{-3pt}
    \scriptsize
    \setlength{\tabcolsep}{3.4pt}
    \renewcommand{\arraystretch}{1.14}
    \resizebox{\linewidth}{!}{\begin{tabular}{@{}lccccc@{\hspace{7pt}}ccccc@{}}
        \toprule
        & \multicolumn{5}{c}{\textbf{Cosmos3-Nano}} &
        \multicolumn{5}{c}{\textbf{Cosmos3-Super}} \\
        \cmidrule(lr){2-6}\cmidrule(lr){7-11}
        \textbf{MLLM interface} &
        \textbf{N0\textsuperscript{\textdagger}} & \textbf{N1} & \textbf{N2\textsuperscript{\textdagger}} & \textbf{N3} & \textbf{N4\textsuperscript{\textdagger}} &
        \textbf{S0\textsuperscript{\textdagger}} & \textbf{S1} & \textbf{S2\textsuperscript{\textdagger}} & \textbf{S3} & \textbf{S4\textsuperscript{\textdagger}} \\
        \midrule
        Pooled prefix &
        \cellcolor{NanoHigh!27!white}3.0995 & \cellcolor{NanoHigh!46!white}3.1617 & \cellcolor{NanoHigh!24!white}3.0896 &
        \cellcolor{NanoHigh!29!white}3.1070 & \cellcolor{NanoHigh!55!white}3.1891 &
        \cellcolor{SuperHigh!21!white}3.0821 & \cellcolor{SuperHigh!43!white}3.1318 & \cellcolor{SuperHigh!24!white}3.0896 &
        \cellcolor{SuperHigh!42!white}3.1294 & \cellcolor{SuperHigh!24!white}3.0896 \\
        Projected tactile sequence &
        \cellcolor{NanoHigh!9!white}3.0423 & \cellcolor{NanoHigh!56!white}3.1915 & \cellcolor{NanoHigh!24!white}3.0920 &
        \cellcolor{NanoHigh!21!white}3.0821 & \cellcolor{NanoHigh!0!white}3.0149 &
        \cellcolor{SuperHigh!31!white}3.1045 & \cellcolor{SuperHigh!74!white}3.2015 & \cellcolor{SuperHigh!47!white}3.1418 &
        \cellcolor{SuperHigh!23!white}3.0871 & \cellcolor{SuperHigh!35!white}3.1144 \\
        Native tactile sequence, frozen encoder &
        \cellcolor{NanoHigh!46!white}3.1592 & \cellcolor{NanoHigh!21!white}3.0821 & \cellcolor{NanoHigh!2!white}3.0224 &
        \cellcolor{NanoHigh!54!white}3.1841 & \cellcolor{NanoHigh!59!white}3.2015 &
        \cellcolor{SuperHigh!49!white}3.1468 & \cellcolor{SuperHigh!23!white}3.0871 & \cellcolor{SuperHigh!53!white}3.1542 &
        \cellcolor{SuperHigh!0!white}3.0348 & \cellcolor{SuperHigh!70!white}3.1940 \\
        Native tactile sequence, adapted encoder &
        \cellcolor{NanoHigh!47!white}3.1642 & \cellcolor{NanoHigh!43!white}3.1493 & \cellcolor{NanoHigh!19!white}3.0746 &
        \cellcolor{NanoHigh!50!white}3.1716 & \cellcolor{NanoHigh!100!white}\textbf{3.3308} &
        \cellcolor{SuperHigh!51!white}3.1493 & \cellcolor{SuperHigh!2!white}3.0398 & \cellcolor{SuperHigh!32!white}3.1070 &
        \cellcolor{SuperHigh!46!white}3.1393 & \cellcolor{SuperHigh!100!white}\textbf{3.2612} \\
        \bottomrule
    \end{tabular}}
    \vspace{-2pt}
    \parbox{\linewidth}{\scriptsize\textsuperscript{\textdagger} For tactile-sequence interfaces, the encoder
    exposes intermediate tactile readouts to DeepStack. Others use only the final tactile readout.}
    \vspace{-10pt}
\end{table}

\begin{table}
    \centering
    \caption{\textbf{Tactile and visual contributions to response quality.}
    Parentheses report the absolute change from default setting (tactile+vision), with green indicating an increase and red a decrease.}
    \label{tab:modality-ablation}
    \vspace{-3pt}
    \scriptsize
    \setlength{\tabcolsep}{4.0pt}
    \renewcommand{\arraystretch}{1.22}
    \resizebox{\linewidth}{!}{\begin{tabular}{@{}lrrrrrrr@{}}
        \toprule
        \textbf{Input} & \multicolumn{1}{c}{\textbf{TVL}} &
        \multicolumn{1}{c}{\textbf{UniTouch}} &
        \multicolumn{1}{c}{\shortstack{\textbf{OctoPI}\\\textbf{7B}}} &
        \multicolumn{1}{c}{\shortstack{\textbf{OctoPI}\\\textbf{13B}}} &
        \multicolumn{1}{c}{\shortstack{\textbf{OctoPI-1.5}\\\textbf{7B}}} &
        \multicolumn{1}{c}{\shortstack{\textbf{NativeTouch}\\\textbf{Nano}}} &
        \multicolumn{1}{c}{\shortstack{\textbf{NativeTouch}\\\textbf{Super}}} \\
        \midrule
        \rowcolor{gray!10}
        \textbf{Tactile + vision} & 3.0498 & 1.7985 & 2.2313 &
        2.2836 & 2.6194 & 3.3308 & 3.2612 \\
        Tactile only &
        \makecell[r]{2.5075\\[-2.5pt]\drd{0.542}} &
        \makecell[r]{1.8458\\[-2.5pt]\dgr{0.047}} &
        \makecell[r]{1.7114\\[-2.5pt]\drd{0.520}} &
        \makecell[r]{1.5572\\[-2.5pt]\drd{0.726}} &
        \makecell[r]{2.2413\\[-2.5pt]\drd{0.378}} &
        \makecell[r]{2.9627\\[-2.5pt]\drd{0.368}} &
        \makecell[r]{2.8308\\[-2.5pt]\drd{0.430}} \\
        Vision only &
        \makecell[r]{3.0224\\[-2.5pt]\drd{0.027}} &
        \makecell[r]{1.7114\\[-2.5pt]\drd{0.087}} &
        \makecell[r]{2.2662\\[-2.5pt]\dgr{0.035}} &
        \makecell[r]{2.2910\\[-2.5pt]\dgr{0.007}} &
        \makecell[r]{2.4751\\[-2.5pt]\drd{0.144}} &
        \makecell[r]{3.0597\\[-2.5pt]\drd{0.271}} &
        \makecell[r]{3.1542\\[-2.5pt]\drd{0.107}} \\
        Mismatched tactile &
        \makecell[r]{2.9428\\[-2.5pt]\drd{0.107}} &
        \makecell[r]{1.7587\\[-2.5pt]\drd{0.040}} &
        \makecell[r]{2.2662\\[-2.5pt]\dgr{0.035}} &
        \makecell[r]{2.1468\\[-2.5pt]\drd{0.137}} &
        \makecell[r]{2.5174\\[-2.5pt]\drd{0.102}} &
        \makecell[r]{3.1020\\[-2.5pt]\drd{0.229}} &
        \makecell[r]{3.0945\\[-2.5pt]\drd{0.167}} \\
        Mismatched vision &
        \makecell[r]{2.3085\\[-2.5pt]\drd{0.741}} &
        \makecell[r]{1.5448\\[-2.5pt]\drd{0.254}} &
        \makecell[r]{2.2711\\[-2.5pt]\dgr{0.040}} &
        \makecell[r]{2.2512\\[-2.5pt]\drd{0.032}} &
        \makecell[r]{1.9602\\[-2.5pt]\drd{0.659}} &
        \makecell[r]{2.3682\\[-2.5pt]\drd{0.963}} &
        \makecell[r]{2.3657\\[-2.5pt]\drd{0.896}} \\
        \midrule
        Tactile-only training &
        \makecell[r]{--} & \makecell[r]{--} & \makecell[r]{--} &
        \makecell[r]{--} & \makecell[r]{--} &
        \makecell[r]{3.0448\\[-2.5pt]\drd{0.286}} &
        \makecell[r]{2.9353\\[-2.5pt]\drd{0.326}} \\
        Vision-only training &
        \makecell[r]{--} & \makecell[r]{--} & \makecell[r]{--} &
        \makecell[r]{--} & \makecell[r]{--} &
        \makecell[r]{3.2512\\[-2.5pt]\drd{0.080}} &
        \makecell[r]{3.2015\\[-2.5pt]\drd{0.060}} \\
        \bottomrule
    \end{tabular}}
\end{table}

\paragraph{Does tactile evidence improve physical understanding?}
Table~\ref{tab:modality-ablation} compares joint input with tactile only, vision only, mismatched tactile, and mismatched vision input. We also train NativeTouch models using only one modality. For the systems that clearly exceed the prior only control and perform best with joint input, both missing and mismatched vision reduce response quality. Removing vision lowers scores by 0.368 to 0.542, while mismatched vision lowers them by 0.659 to 0.963. Removing tactile at inference also reduces both NativeTouch scores. 
Its vision only trained models raises the raw Cosmos3 judge scores from 2.3060 to 3.2512 on Nano and from 1.9055 to 3.2015 on Super, leaving gaps of only 0.080 and 0.060 from the models trained with tactile and visual inputs.
The observed scores therefore support a small contribution from tactile input, although vision accounts for most of the benchmark performance. Tactile input therefore improves the reported scores, but the small training differences show that vision provides most of the information rewarded by this benchmark.

Compared with several public systems, NativeTouch is less affected by missing vision but more affected by mismatched inputs. Both tactile and visual mismatches cause the largest score reductions in the table. These results suggest that NativeTouch uses information from both modalities and that conflicting evidence can disrupt its response. Appendix~\ref{sec:additional-qualitative-examples} presents further analysis at the example and descriptor levels.

\section{Related Work}
\label{sec:related}

\paragraph{Visual tactile alignment.}
Vision based tactile sensors represent contact through tactile images. Since paired tactile data are limited, existing methods use visual, textual, and cross sensor signals to learn transferable features. SSVTP uses registered visual and tactile observations, while UniTouch aligns data from different tactile sensors with pretrained image embeddings~\citep{kerr2023ssvtp,yang2024unitouch}. AnyTouch uses image, text, and cross sensor supervision. AnyTouch~2 further includes temporal deformation, action, and force objectives~\citep{feng2025anytouch,feng2026anytouch2}. Sparsh takes a different approach by learning from unlabeled tactile data~\citep{higuera2024sparsh}. Together, these methods produce transferable tactile representations whose targets remain outside the downstream MLLM.

\paragraph{Tactile Interfaces for MLLM.} Tactile models use several interfaces to deliver tactile features to downstream MLLM models. TVL pools visual and tactile features and projects them into one prefix token for LLaMA~2~\citep{fu2024tvl}. VitaTouch uses Q-Formers to compress these features into a small set of prefix tokens~\citep{zong2026vitatouch}. OctoPI and SToLa preserve a tactile patch sequence but transform it with a learned adapter before passing it to Vicuna~\citep{yu2024octopi,cheng2026stola}. VTLA instead processes tactile frames through the frozen Qwen2 VL vision path~\citep{zhang2025vtla}. OmniVTLA provides an action model with two tactile streams. One is initialized through visual pretraining, while the other is aligned with image and text outputs~\citep{cheng2025omnivtla}.

These approaches either align tactile features outside the downstream model, transform them at its input, or process tactile frames through an existing visual path. NativeTouch integrates tactile features into the hierarchy itself by matching the intermediate and final visual representations used by the MLLM. It inserts the final tactile sequence into reserved prompt positions and delivers intermediate features through DeepStack.

\section{Limitations}
\label{sec:limitations}

Although NativeTouch improves tactile understanding, its best judge score is 3.3308 out of 10, showing that substantial room for improvement remains. Its tactile capability is mainly limited by the available training data. HCT and SSVTP contain single tactile frames paired with third person images. These pairs support semantic associations but provide limited information about contact geometry and changes during contact. Their short property descriptions also provide weak supervision for converting tactile evidence into language, while detailed reasoning annotations are scarce. At the time of writing, no large public dataset combining well-registered visual and tactile observations, temporal tactile signals, and rich language supervision has been released. Such data is an important next step toward realizing the benefit of the modern MLLM capability.

On the other side, The tactile benchmark also has limitations in its released training and evaluation splits. Some evaluation examples have nearby observations in training, while some evaluation adjectives are absent from the training vocabulary, as detailed in Appendix~\ref{sec:data-scope}. We retain the released split to preserve comparisons with prior systems, since creating and evaluating a new split is beyond the scope of this work. A cleaner separation of training and evaluation data would provide a stronger test of generalization.

\section{Conclusion}
\label{sec:conclusion}

We introduced NativeTouch to combine visual observations with tactile sensing for physical understanding. NativeTouch aligns a tactile encoder with the intermediate and final visual features used by a hierarchical MLLM, then delivers tactile features through dedicated tokens and DeepStack. This design enables both NativeTouch models to achieve higher judge scores than every evaluated public model. On the HCT and SSVTP benchmark, the Nano and Super versions show numerical relative gains over TVL of 65.12\% and 62.15\% in CKA, 5.59\% and 6.23\% in tactile to vision Top 1 retrieval, and 9.21\% and 6.93\% in judge score. Controlled ablations show that native hierarchical alignment performs best when paired with native tactile tokens, although vision provides most of the response quality. The remaining gap motivates better visual and tactile registration, temporal tactile observations, and richer language supervision.

\bibliographystyle{plainnat}
\bibliography{references}

\clearpage
\appendix
\section*{Appendix}
\section{Evaluation Metrics}
\label{sec:metrics}

All metrics use the same $N=402$ evaluation examples, with 356 from HCT and 46 from SSVTP.
We measure representation quality with retrieval accuracy, linear CKA, and two geometry diagnostics.
We measure generation quality with teacher forced label perplexity and an LLM judge.

\subsection{Retrieval accuracy with Top-1 and Top-5}
\label{sec:metric-retrieval}

We compute all retrieval metrics from one $N \times N$ affinity matrix over the full evaluation set. After $L_2$ normalization, $A_{ij}=\langle q_i,c_j\rangle$ gives the cosine similarity between query $i$ and candidate $j$. Let $G_{ij}=1$ when they form a ground truth match. Let $\mathcal{S}_k(A_i)$ contain the indices of the $k$ largest values in row $i$. Directional Top-$k$ accuracy is
\[
    \mathrm{Top}\text{-}k_{\,a \rightarrow b}
    = \frac{100}{N}\sum_{i=1}^{N}
    \mathbf{1}\!\left[
        \sum_{j \in \mathcal{S}_k(A_i)} G_{ij} > 0
    \right].
\]
The reverse direction uses $A^{\top}$ and $G^{\top}$. We report the mean of both directions
\[
    \mathrm{Top}\text{-}k
    = \frac{1}{2}\left(
        \mathrm{Top}\text{-}k_{\,a \rightarrow b}
        + \mathrm{Top}\text{-}k_{\,b \rightarrow a}
    \right).
\]
Tactile to vision, tactile to text, and vision to text retrieval use the same computation. They differ only in how $G$ is defined, as described below.

\paragraph{Tactile--vision retrieval}
For tactile query $i$, only image $i$ is a ground truth match. We therefore use the diagonal of the affinity matrix as the ground
truth and apply exact index matching $G=G^{\mathrm{vision}}=I_N$. Tables~\ref{tab:encoder-results} and~\ref{tab:hierarchical-readout-ablation} report Top-1 and Top-5 using this exact index matching.

\paragraph{Tactile--text and vision--text retrieval with a matched median threshold}

Unlike tactile--vision retrieval, text retrieval can have several valid matches because many captions describe the same surface properties. Exact index matching may therefore mark a valid match as incorrect. Following TVL~\citep{fu2024tvl}, we define
\[
G^{\mathrm{text}}_{ij}
=
\mathbf{1}\!\left[\langle u_i,u_j\rangle>\gamma\right],
\]
where $u_i$ is the embedding of caption $i$ and $\gamma$ is the evaluation cutoff.

Caption similarities change across embedding spaces, so one absolute cutoff does not provide the same matching criterion in every space. The TVL cutoff $\gamma=0.6356$ reflects the OpenCLIP text space. Its positive rate
$
r(\gamma)
=
\frac{1}{N^2}
\sum_{ij}G^{\mathrm{text}}_{ij}
$
varies across the six spaces in Table~\ref{tab:threshold-calibration}.

We therefore set $\gamma$ to the median of the off diagonal caption similarities within each space. The diagonal is excluded because every caption has cosine similarity $1$ with itself. This matched median gives $r=0.501$ in every space. We use it for the Tactile--Text and Vision--Text columns of Table~\ref{tab:encoder-results}. Because each score also depends on the text tower, we compare scores only within each row block.

\begin{table}[b]
    \centering
    \caption{\textbf{Why Table~\ref{tab:encoder-results} uses a matched median threshold.}
    The published cutoff gives different positive rates across evaluation spaces. The matched median
    keeps $r$ at $0.501$.}
    \label{tab:threshold-calibration}
    \vspace{-3pt}
    \small
    \setlength{\tabcolsep}{8pt}
    \renewcommand{\arraystretch}{1.08}
    \begin{tabular}{@{}lrrr@{}}
        \toprule
        & \textbf{Published cutoff} & \multicolumn{2}{c}{\textbf{Matched median}} \\
        \cmidrule(lr){2-2}\cmidrule(l){3-4}
        \textbf{Evaluation space} & $r(0.6356)$ & $\gamma$ & $r(\gamma)$ \\
        \midrule
        OpenCLIP L/14 text     & 0.435 & 0.6185 & 0.501 \\
        ImageBind text         & 0.191 & 0.5358 & 0.501 \\
        DataComp B/16 text     & 0.809 & 0.6941 & 0.501 \\
        OpenAI CLIP L/14 text  & 0.999 & 0.7908 & 0.501 \\
        Cosmos3-Nano    & 0.874 & 0.7223 & 0.501 \\
        Cosmos3-Super   & 0.985 & 0.8395 & 0.501 \\
        \bottomrule
    \end{tabular}
\end{table}

\subsection{Linear CKA}
\label{sec:metric-cka}

Let $X \in \mathbb{R}^{N \times d_1}$ and $Y \in \mathbb{R}^{N \times d_2}$ contain the centered tactile and paired frozen vision features. Linear CKA~\citep{kornblith2019cka} is
\[
\mathrm{CKA}(X,Y)
=
\frac{\langle K,L\rangle_F}
{\|K\|_F\|L\|_F},
\qquad
K=XX^\top,
\qquad
L=YY^\top.
\]
The entries $K_{ij}=x_i^\top x_j$ and $L_{ij}=y_i^\top y_j$ describe pairwise geometry within each modality. Both matrices have size $N \times N$, so CKA score can compare representations with different dimensions cross different space. It lies in $[0,1]$ and is unchanged by orthogonal transformations or isotropic scaling.

When both modalities occupy the same backbone space, retrieval uses the cross modality matrix $A=XY^\top$. Top 1 succeeds when $A_{ii}$ is the largest value in row $i$. It therefore requires direct cosine alignment. CKA instead compares $K$ and $L$. If $Y=XQ$ for an orthogonal matrix $Q$, then $YY^\top=XX^\top$ and CKA equals $1$, although $A_{ii}$ need not be the largest value in its row. Top 1 measures direct alignment, while CKA measures shared pairwise geometry.

\subsection{Additional alignment metrics}
\label{sec:metric-geometry}

In addition to retrieval and linear CKA, Appendix Table~\ref{tab:hierarchical-readout-ablation} reports paired cosine and PC3 gain.

\textbf{Paired cosine} is the mean cosine between paired tactile and vision features
$\frac{1}{N}\sum_{i=1}^{N}\langle t_i,v_i\rangle,$
where both features have unit length. It measures direct alignment between paired features. CKA can be high while paired cosine is near zero when the representations share structure under a rotation that cosine does not capture.

\textbf{PC3 gain} follows the all but the top method~\citep{mu2018allbutthetop}. We estimate the top three principal directions of the centered frozen vision features by SVD, remove them from both modalities, and recompute symmetrized Top 1. PC3 gain is the difference between the adapted and frozen encoders after this removal. Because the directions are estimated from the evaluation set, PC3 gain is transductive and does not measure generalization.

\subsection{Generation metrics}
\label{sec:judge-rubric}

\paragraph{Label perplexity.}
We compute label perplexity as the exponential of the mean token cross entropy on the reference response tokens under teacher forcing, with prompt tokens excluded. We compare it only within the same training stage and use pretraining perplexity for the matched interface comparison.

\paragraph{Judge protocol.}
All judge scores use GPT-5.4-Nano with the same system message, evaluation prompt, and reference label file for all test examples. We generate one response per example with the default API sampling settings and adopt the TVL rubric~\citep{fu2024tvl} below.

\begin{quote}
\begin{minipage}{\linewidth}
\footnotesize
\setlength{\parindent}{0pt}
\textbf{System message.} You are a helpful and precise assistant for checking the quality of the answer.
\par\vspace{3pt}
\textbf{Evaluation prompt.}
\par\vspace{2pt}
\texttt{[User Question]:} This image gives tactile feelings of?
\par\vspace{2pt}
\texttt{[Assistant Response]:} \emph{generated response}
\par\vspace{2pt}
\texttt{[Correct Response]:} \emph{human reference annotation}
\par\vspace{3pt}
We would like to request your feedback on the performance of an AI assistant in response to the user
question displayed above. The user asks the question on observing an image. The assistant's response is
followed by the correct response.
\par\vspace{3pt}
Please evaluate the assistant's response based on how closely it matches the correct response which
describes tactile feelings. Please compare only the semantics of the answers. DO NOT consider grammatical
errors in scoring the assistant. The assistant receives an overall score on a scale of 1 to 10, where a
higher score indicates better overall performance.
\par\vspace{3pt}
Please first output a single line containing only one value indicating the score for the assistant. In the
subsequent line, please provide a comprehensive explanation of your evaluation, avoiding any potential
bias.
\end{minipage}
\end{quote}

\section{Extended Results}

\subsection{Layerwise Encoder Alignment}
\label{sec:layerwise-encoder-alignment}

Table~\ref{tab:encoder-results} reports metrics only for the final output. Since DeepStack consumes intermediate features supervised by hierarchical alignment, Table~\ref{tab:hierarchical-readout-ablation} extends the evaluation to blocks 8, 16, and 24. We use the same testset and remove all external alignment heads, including those used for OpenCLIP alignment. We discuss key findings below.

\begin{table}
    \centering
    \caption{\textbf{Accessibility across native MLLM readouts.}
    All external alignment heads are removed before evaluation. CKA and paired cosine measure
    geometric and pointwise tactile--vision agreement. PC3 gain reports the Top-1 change in percentage
    points from the frozen
    encoder after removing the leading three vision principal directions from both modalities. It is a
    transductive geometry diagnostic fitted on the evaluation set. A superscript $\circ$ marks a readout
    that was probed but not supervised.}
    \label{tab:hierarchical-readout-ablation}
    \vspace{-3pt}
    \scriptsize
    \setlength{\tabcolsep}{3pt}
    \renewcommand{\arraystretch}{1.00}
    \resizebox{\linewidth}{!}{\begin{tabular}{@{}llrrrrrrrrrr@{}}
        \toprule
        & & \multicolumn{5}{c}{\textbf{Cosmos3-Nano}} &
        \multicolumn{5}{c}{\textbf{Cosmos3-Super}} \\
        \cmidrule(lr){3-7}\cmidrule(l){8-12}
        \textbf{Alignment and supervision} & \textbf{Readout} &
        \textbf{T--V Top-1} & \textbf{Top-5} & \textbf{CKA} & \textbf{Pair cos.} & \textbf{PC3 gain} &
        \textbf{T--V Top-1} & \textbf{Top-5} & \textbf{CKA} & \textbf{Pair cos.} & \textbf{PC3 gain} \\
        \midrule
        Frozen initialization (N0/S0) & Block 8 & 0.75 & 2.36 & 0.295 & --- & --- & 0.37 & 1.87 & 0.299 & --- & --- \\
        & Block 16 & 0.62 & 1.99 & 0.380 & --- & --- & 0.62 & 2.61 & 0.377 & --- & --- \\
        & Block 24 & 0.62 & 1.99 & 0.323 & --- & --- & 0.37 & 2.11 & 0.289 & --- & --- \\
        & Output & 0.37 & 1.24 & 0.349 & --- & --- & 0.12 & 1.87 & 0.373 & --- & --- \\
        \addlinespace[1pt]
        OpenCLIP output only (N1/S1) & Block 8$^{\circ}$ & 0.12 & 2.11 & 0.269 & 0.535 & $-0.50$ & 1.00 & 2.74 & 0.286 & 0.581 & 0.00 \\
        & Block 16$^{\circ}$ & 0.75 & 3.61 & 0.379 & 0.254 & 0.25 & 1.12 & 4.35 & 0.400 & 0.381 & $-0.37$ \\
        & Block 24$^{\circ}$ & 0.62 & 2.24 & 0.472 & 0.252 & 0.75 & 0.12 & 1.99 & 0.395 & 0.360 & 0.00 \\
        & Output & 1.00 & 3.61 & 0.511 & 0.003 & $-0.75$ & 1.00 & 5.72 & 0.505 & $-0.038$ & 1.12 \\
        \addlinespace[1pt]
        OpenCLIP hierarchy (N2/S2) & Block 8 & 0.25 & 1.37 & 0.320 & 0.238 & $-0.25$ & 0.37 & 1.87 & 0.300 & $-0.054$ & $-0.12$ \\
        & Block 16 & 0.62 & 3.73 & 0.460 & 0.080 & 0.62 & 0.50 & 2.86 & 0.477 & 0.113 & 0.00 \\
        & Block 24 & 0.12 & 1.74 & 0.528 & 0.233 & 0.00 & 0.75 & 2.11 & 0.462 & 0.144 & 0.25 \\
        & Output & 0.62 & 2.99 & 0.525 & $-0.001$ & 0.12 & 0.87 & 3.36 & 0.525 & $-0.006$ & 0.00 \\
        \addlinespace[1pt]
        Native output only (N3/S3) & Block 8$^{\circ}$ & 0.25 & 1.49 & 0.250 & 0.506 & $-0.12$ & 0.37 & 2.74 & 0.272 & 0.555 & $-0.12$ \\
        & Block 16$^{\circ}$ & 2.61 & 9.08 & 0.427 & 0.256 & 1.62 & 2.74 & 10.45 & 0.418 & 0.404 & 2.49 \\
        & Block 24$^{\circ}$ & 3.98 & 12.94 & 0.475 & 0.213 & 15.30 & 8.08 & 19.28 & 0.412 & 0.390 & 19.15 \\
        & Output & 54.23 & 81.72 & 0.599 & 0.551 & 78.23 & 52.36 & 79.10 & 0.609 & 0.674 & 78.11 \\
        \addlinespace[1pt]
        \rowcolor{gray!10}
        NativeTouch hierarchy (N4/S4) & Block 8 & 41.17 & 72.39 & 0.478 & 0.713 & 70.90 & 37.31 & 70.15 & 0.491 & 0.683 & 69.90 \\
        \rowcolor{gray!10}
        & Block 16 & 77.61 & 97.01 & 0.721 & 0.763 & 79.73 &
        78.86 & \textbf{96.89} & 0.752 & 0.798 & 78.73 \\
        \rowcolor{gray!10}
        & Block 24 & 73.63 & 94.15 & 0.829 & 0.743 & 82.34 & 77.36 & 94.78 & 0.758 & 0.849 & 82.09 \\
        \rowcolor{gray!10}
        & Output & \textbf{82.21} & \textbf{97.64} & \textbf{0.890} & \textbf{0.882} & \textbf{83.46} &
        \textbf{82.71} & 96.77 & \textbf{0.874} & \textbf{0.907} & \textbf{82.59} \\
        \bottomrule
    \end{tabular}}
\end{table}

\paragraph{Native alignment should match the deployed feature space.}
After removing the external heads, the frozen and OpenCLIP aligned encoders reach no more than $1.12\%$ tactile to vision Top 1. Native output only alignment raises final output Top 1 to $54.23\%$ on Nano and $52.36\%$ on Super, but its intermediate features remain weak. This contrast shows that both the alignment space and the supervised layers affect feature accessibility.

\paragraph{Hierarchical native alignment improves every evaluated layer.}
Hierarchical native alignment achieves the highest Top 1, Top 5, CKA, paired cosine, and PC3 gain at every layer on both backbones. At block 16, it raises Top 1 from $2.61\%$ to $77.61\%$ on Nano and from $2.74\%$ to $78.86\%$ on Super compared with native output only alignment. It also raises final output Top 1 from $54.23\%$ to $82.21\%$ on Nano and from $52.36\%$ to $82.71\%$ on Super. Thus, intermediate supervision improves the features consumed by DeepStack while also strengthening the final output.

\subsection{Ablation on DeepStack}
\label{sec:deepstack-ablation}

The main comparisons in Section~\ref{sec:ablations-analysis} vary hierarchical supervision and DeepStack together. To isolate the effect of DeepStack, Table~\ref{tab:deepstack-2x2} varies its use during training and evaluation independently. The training setting determines the forward pass used to optimize the weights. The evaluation setting determines the forward pass used to generate the responses.

\begin{table}
    \centering
    \caption{\textbf{DeepStack as a training and an inference switch.}}
    \label{tab:deepstack-2x2}
    \small
    \begin{tabular}{@{}lccc@{}}
        \toprule
        & & \multicolumn{2}{c}{\textbf{DeepStack at evaluation}} \\
        \cmidrule(l){3-4}
        \textbf{Model} & \textbf{DeepStack in training} & \textbf{ON} & \textbf{OFF} \\
        \midrule
        \multirow{2}{*}{N3 (Nano, output-only)}    & ON  & 3.2139 & 3.2363 \\
                                                   & OFF & 3.1915 & 3.1716 \\
        \addlinespace[4pt]
        \multirow{2}{*}{N4 (Nano, hierarchical)}   & ON  & 3.3308 & 3.2363 \\
                                                   & OFF & 3.2114 & 3.2152 \\
        \midrule
        \multirow{2}{*}{S3 (Super, output-only)}   & ON  & 3.1269 & 3.1940 \\
                                                   & OFF & 3.1517 & 3.1393 \\
        \addlinespace[4pt]
        \multirow{2}{*}{S4 (Super, hierarchical)}  & ON  & 3.2612 & 3.2301 \\
                                                   & OFF & 3.1990 & 3.2040 \\
        \bottomrule
    \end{tabular}
\end{table}

\paragraph{DeepStack benefits depend on intermediate supervision.}

Training and evaluation show different effects. Training with DeepStack improves the average score of all four models by $0.0150$ to $0.0703$ across both evaluation settings. Its observed benefit at evaluation occurs only for N4 and S4, whose intermediate readouts were supervised. Removing DeepStack lowers their scores by $0.0945$ and $0.0311$, although they still score $3.2363$ and $3.2301$. For checkpoints trained without DeepStack, enabling it changes the score by at most $0.02$. Thus, the observed benefit at evaluation depends on supervised intermediate readouts.

\subsection{Ablation on Alignment Objective}
\label{sec:design-constants}

The alignment objective contains three design choices. These are whether to apply a caption target at the output, how much weight to assign the intermediate readouts, and how much weight to assign the direct cosine term. We use $w_\ell = 0.3$ and $\lambda = 1$ in the main setting. For student readout $s$ and frozen target $t$, the loss at each layer is $\mathcal{L}_\ell = \mathrm{InfoNCE}(s,t) + \lambda\left(1 - \cos(s,t)\right)$. We retrained the encoder by varying one choice at a time while holding the others fixed, and carried it through pretraining and instruction tuning to generation.  Table~\ref{tab:design-constants} reports six ablations on the NativeTouch Nano and includes the frozen tower as an unaligned reference. We discuss key findings below.

\paragraph{InfoNCE alone does not preserve representation geometry.}
Table~\ref{tab:design-constants} shows that removing the cosine term by setting $\lambda = 0$ increases tactile to vision Top 1 from $0.37$ to $31.59$ relative to the frozen tower, while CKA decreases from $0.349$ to $0.326$. This is the only trained setting with CKA below the frozen tower. In comparison, the best setting reaches $82.21$ Top 1, $0.890$ CKA, and a generation score of $3.3308$. These results show that improved retrieval alone does not ensure preservation of the visual representation geometry consumed by the MLLM.

\paragraph{The caption target weakens native alignment.}
Table~\ref{tab:design-constants} shows that removing the caption target increases tactile to vision Top 1 from $57.21$ to $82.21$, CKA from $0.648$ to $0.890$, and the generation score from $3.1866$ to $3.3308$. Tactile to text Top 1 also surprisingly increases from $52.36$ to $58.46$. The caption target serves a different role here than it does in CLIP, which helps explain these gains. It mean pools the MLLM token embeddings to form the caption target, rather than using the overall semantic representation produced by CLIP. Thus, semantic information should reach the tactile representation through the aligned vision features without direct text supervision.

\begin{table}[H]
    \centering
    \caption{\textbf{Ablation on Alignment Objective.}  The first four
    columns give the objective itself: $\lambda$, the intermediate readout weight $w_8 = w_{16} = w_{24}$,
    the output weight $w_o$, and $w_o^{C}$, the weight on the caption target relative to the
    vision target at the same readout. The italic row is the
    frozen tower, which receives no alignment at all and so carries no weights. The
    $w_{8,16,24} = 0$ row is N3 in Table~\ref{tab:encoder-results} and the $w_o^{C} = 0$ row is
    N4.}
    \label{tab:design-constants}
    \small
    \setlength{\tabcolsep}{3pt}
    \begin{tabular}{@{}cccc cc ccc c@{}}
        \toprule
        \multicolumn{4}{c}{\textbf{objective}} & \multicolumn{2}{c}{\textbf{tactile--text}} &
        \multicolumn{3}{c}{\textbf{tactile--vision}} & \textbf{generation} \\
        \cmidrule(lr){1-4} \cmidrule(lr){5-6} \cmidrule(lr){7-9} \cmidrule(l){10-10}
        $\boldsymbol{\lambda}$ & $\boldsymbol{w_{8,16,24}}$ & $\boldsymbol{w_o}$ &
        $\boldsymbol{w_o^{C}}$ &
        \textbf{Top-1} & \textbf{Top-5} &
        \textbf{Top-1} & \textbf{Top-5} & \textbf{CKA} &
        \textbf{judge} \\
        \midrule
        \textit{0} & \textit{0} & \textit{0} & \textit{0}
            & \textit{48.38} & \textit{81.34} & \textit{0.37} & \textit{1.24} & \textit{0.349} & --- \\
        \midrule
        0 & 0.3 & 1 & 1 & 56.47 & 82.71 & 31.59 & 59.70 & 0.326 & 3.1517 \\
        1 & 0 & 1 & 1 & 45.27 & 85.95 & 54.23 & 81.72 & 0.599 & 3.1716 \\
        1 & 0.3 & 1 & 1 & 52.36 & 85.95 & 57.21 & 84.95 & 0.648 & 3.1866 \\
        1 & 1.0 & 1 & 1 & 58.96 & 88.81 & 55.97 & 83.33 & 0.661 & 3.2015 \\
        1 & 1.0 & 1 & 0 & 59.33 & 82.96 & 81.84 & 97.51 & 0.885 & 3.2985 \\
        1 & 0.3 & 1 & 0 & 58.46 & 82.46 & 82.21 & 97.64 & 0.890 & 3.3308 \\
        \bottomrule
    \end{tabular} \end{table}

\subsection{Paired Uncertainty of the Judge Score}
\label{sec:judge-uncertainty}

The judge scores in Table~\ref{tab:ablation-map} are means from a single run and are reported without uncertainty estimates. We therefore compare NativeTouch with each baseline on the same test set generation and calculate the score difference for each example. Table~\ref{tab:design-constants} reports two sided Wilcoxon signed rank $p$ values and 95\% percentile bootstrap intervals for the mean paired differences. Only the interval for NativeTouch Nano versus TVL excludes zero, but the corresponding Wilcoxon test is not significant.

\begin{table}
    \centering
    \caption{\textbf{Paired significance of the judge score.}
    Each cell reports the Wilcoxon $p$ value and 95\% bootstrap interval for the paired judge score difference between NativeTouch and a baseline. NativeTouch uses the adapted N4 or S4 encoder, a native tactile sequence, and DeepStack. Positive values favor NativeTouch. Bootstrap intervals use 100{,}000 samples with seed 42.}
    \small
    \setlength{\tabcolsep}{5pt}
    \resizebox{\linewidth}{!}{\begin{tabular}{@{}lcc@{}}
        \toprule
        & \textbf{NativeTouch Nano} & \textbf{NativeTouch Super} \\
        \cmidrule(lr){2-2}\cmidrule(l){3-3}
        \textbf{Baseline} & $p$ / 95\% CI & $p$ / 95\% CI \\
        \midrule
        TVL
            & 0.141 / $[+0.008, +0.373]$ & 0.567 / $[-0.055, +0.301]$ \\
        Native sequence with frozen N0/S0 encoder
            & 0.775 / $[-0.057, +0.219]$ & 0.625 / $[-0.124, +0.174]$ \\
        Pooled prefix with OpenCLIP aligned N1/S1 encoder
            & 0.672 / $[-0.194, +0.149]$ & 0.813 / $[-0.139, +0.216]$ \\
        Native sequence with output aligned N3/S3 encoder and no DeepStack
            & 0.662 / $[-0.070, +0.207]$ & 0.478 / $[-0.101, +0.168]$ \\
        \bottomrule
    \end{tabular}}
\end{table}

\section{Qualitative and Failure Analysis}
\label{sec:additional-qualitative-examples}

The modality ablation in Table~\ref{tab:modality-ablation} (Section~\ref{sec:ablations-analysis}) summarizes average performance across input conditions. To explain these results, we examine the same 402 examples to determine when each input condition succeeds, and which descriptors the full model recovers. This analysis helps locate bottlenecks in descriptor grounding and modality selection.

\subsection{Example-level modality outcomes}
\label{sec:example-level-modality-outcomes}

At the example level, we group each example according to whether joint, tactile only, and vision only inference score above 3. This threshold marks success because integer scores above 3 exceed the full model mean of 3.3308. Since the conditions use one checkpoint and vary only in their input spans, the groups indicate associations rather than causal modality contributions.

\begin{figure}[t]
    \centering
    \includegraphics[width=0.80\linewidth]{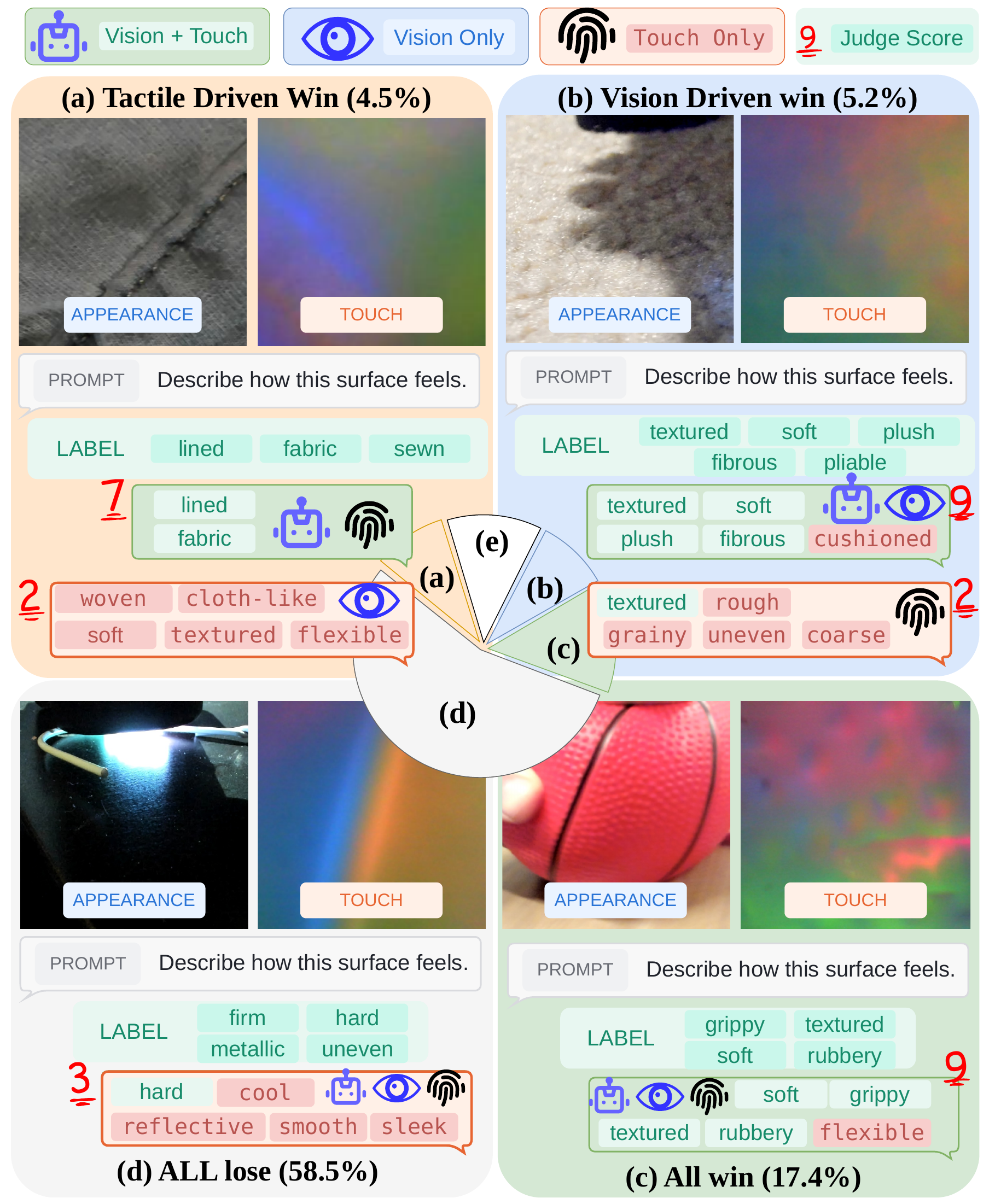}
    \vspace{-8pt}
    \caption{\textbf{Input conditions associated with successful responses.} Each example is classified by whether joint, tactile only, and vision only inference scores above 3. This threshold selects integer scores that exceed the full model mean of 3.3308. Panels (a) through (e) present examples of tactile associated wins, vision associated wins, success under all three conditions, failure under all three conditions, and mixed outcomes. These classes account for 4.5\%, 5.2\%, 17.4\%, 58.5\%, and 14.4\% of the examples, respectively.}
    \label{fig:quality-eval}
\end{figure}

Figure~\ref{fig:quality-eval} presents the proportion of examples in each outcome group together with a representative example. \textbf{Panel (a)} shows tactile associated wins, where tactile only inference succeeds and vision only inference does not. These wins occur in 18 examples (4.5\%) and concentrate on \emph{lined}, \emph{sewn}, \emph{fabric}, and \emph{matte}. The joint response differs from the vision only response in all 18 examples and exactly matches the tactile only response in six, showing that tactile evidence reaches the response. \textbf{Panel (b)} shows 21 vision associated wins (5.2\%), which more often reflect global appearance. \textbf{Panel (c)} shows the 70 examples (17.4\%) in which all three conditions succeed. The tactile and vision associated groups are similar in size and remain rare, consistent with Table~\ref{tab:modality-ablation}.

\textbf{Panel (d)} represents the largest outcome group, comprising 235 examples (58.5\%) where all three conditions fail. These failures often produce the same response. The string \emph{smooth, reflective, hard, cool, sleek} appears 34 times with joint input, 41 times with tactile alone, and 37 times with vision alone. When used as a prior only control across all 402 examples, this string scores 2.1965 without a model or any input, as reported in Table~\ref{tab:mllm-results}. Within this group, \emph{uneven} appears in 120 reference labels, while joint responses produce \emph{smooth} 127 times, \emph{hard} and \emph{cool} 99 times each, and \emph{reflective} 77 times. The descriptor analysis below confirms that these failures share the same vocabulary prior.

\begin{figure}
    \centering
    \includegraphics[width=\linewidth]{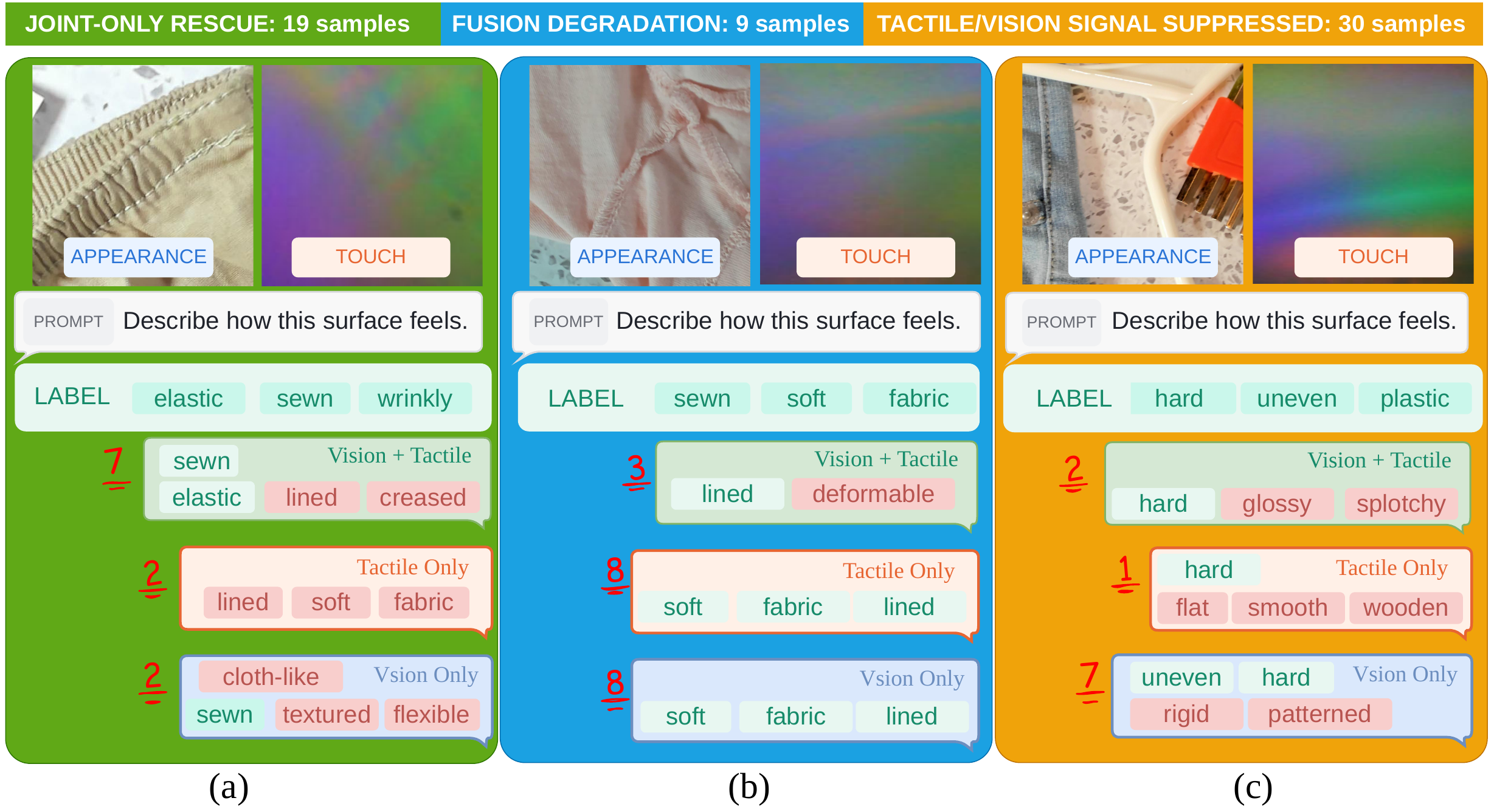}
    \vspace{-15pt}
    \caption{\textbf{Representative mixed outcomes.}
    Green descriptors match the annotations and red descriptors do not. Scores follow joint, tactile only, and vision only order. Panels (a), (b), and (c) show one of 19 joint rescues, one of 9 fusion losses where both single input responses succeed, and one of 30 fusion losses where only vision / tactile succeeds.}
    \label{fig:additional-examples}
    \vspace{-5pt}
\end{figure}

Beyond that, \textbf{Panel (e)} contains the remaining 58 mixed outcomes (14.4\%), with representative examples shown in Figure~\ref{fig:additional-examples}. Joint inference rescues 19 examples that both single input conditions miss, but fails in 39 examples where at least one single input condition succeeds. Among these 39 failures, both single input conditions succeed in 9 cases, only tactile input succeeds in 22, and only vision input succeeds in 8. Across the 39 failures, tactile only inference succeeds in 31 cases and vision only inference in 17. Fusion therefore discards useful tactile evidence more often than useful visual evidence.

Together, the five outcome groups reveal two bottlenecks that help explain Table~\ref{tab:modality-ablation}. The 235 shared failures reveal limited descriptor grounding, and the 39 fusion losses reveal unreliable modality selection. Although NativeTouch makes tactile evidence available to the MLLM, additional supervision is needed to ground, retain, and select it during joint generation.

\subsection{Descriptor-level failure modes}
\label{sec:descriptor-level-failure-modes}

\begin{figure}[H]
    \centering
    \includegraphics[width=0.98\linewidth]{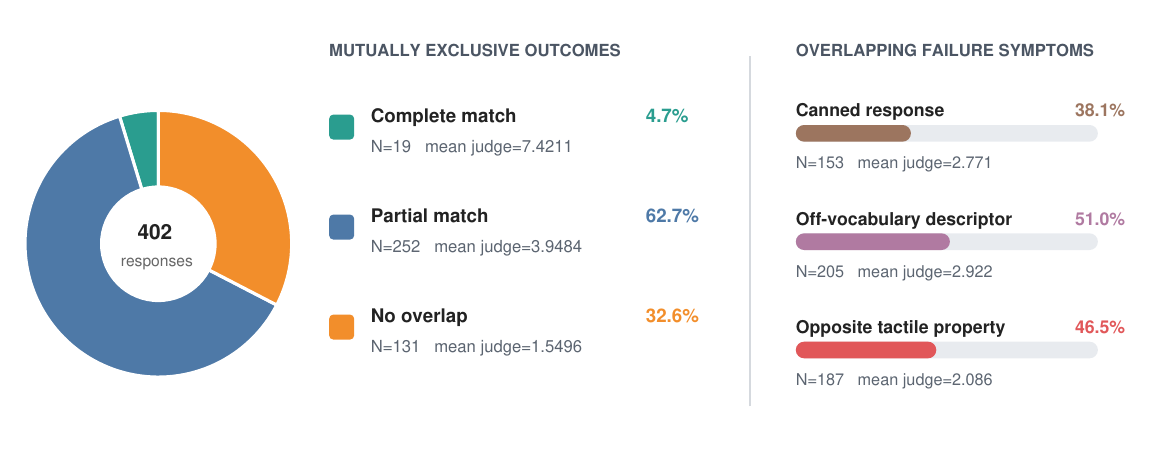}
    \vspace{-24pt}
    \caption{\textbf{Descriptor outcomes and recurring failure symptoms.} The donut chart shows how many of the NativeTouch Nano outputs recover all, some, or none of the reference descriptors. These outcome groups do not overlap. The three failure symptoms may occur together. Every category includes its count, rate, and mean judge score.} 
    \label{fig:failure-distribution}
\end{figure}

To identify descriptor level failures, we analyze the 402 NativeTouch Nano outputs in Figure~\ref{fig:failure-distribution}. The complete, partial, and no overlap groups are mutually exclusive, while the three failure symptoms may overlap. Only 19 outputs (4.7\%) recover every reference descriptor, while 252 (62.7\%) recover some and 131 (32.6\%) recover none. Across all outputs, 153 (38.1\%) contain a common response, 205 (51.0\%) introduce descriptors absent from the label vocabulary, and 187 (46.5\%) contain an opposing tactile property. To examine these errors in more detail, Table~\ref{tab:descriptor-frequency} compares label and generation frequencies for five descriptors. The imbalance extends to both extremes, as \emph{cool} never appears in the labels but is generated in 36.1\% of outputs, while \emph{extruded} and \emph{dented} appear in 4.2\% and 3.2\% of labels but are never generated. Together, these results reveal incomplete grounding and a narrow generation vocabulary.

\begin{table}[H]
    \centering
    \caption{\textbf{Descriptor frequency in human labels and model generations.}
    Difference is the generation rate minus the label rate across the all NativeTouch-Nano outputs.}
    \label{tab:descriptor-frequency}
    \vspace{-3pt}
    \footnotesize
    \setlength{\tabcolsep}{7pt}
    \renewcommand{\arraystretch}{1.18}
    \begin{tabular}{@{}lrrrrr@{}}
        \toprule
        & \textbf{cool} & \textbf{reflective} & \textbf{uneven} & \textbf{extruded} & \textbf{dented} \\
        \midrule
        Human labels & 0.0\% & 0.2\% & 38.8\% & 4.2\% & 3.2\% \\
        Model generations & 36.1\% & 25.6\% & 9.7\% & 0.0\% & 0.0\% \\
        Difference & $+36.1$\% & $+25.4$\% & $-29.1$\% & $-4.2$\% & $-3.2$\% \\
        \bottomrule
    \end{tabular}
\end{table}

\section{Training and Evaluation Data Scope}
\label{sec:data-scope}

To better understand the data used in this study, we examine how each source supports training and evaluation. Table~\ref{tab:data-scope} summarizes the role and partition of every data source. Tactile supervision comes only from HCT and SSVTP, while the remaining corpora retain general capabilities or support the pooled prefix reference. We preserve TVL's released training and test partition without modification. Since HCT is split by frame and SSVTP by capture identity, their columns in Table~\ref{tab:mllm-results} should be interpreted with this difference in mind.

\paragraph{SSVTP evaluation surfaces are unseen during training.} The dataset is partitioned by capture identity, which keeps all 46 evaluation presses out of the training set. A neighboring index may remain in training, but it represents a different press. Compared with a random training press, the adjacent press reduces median RMSE from 0.362 to 0.231 in RGB and from 0.055 to 0.045 in tactile space. Thus, an adjacent press is only slightly more similar than an unrelated one.

\begin{figure}
    \centering
    \includegraphics[width=\linewidth]{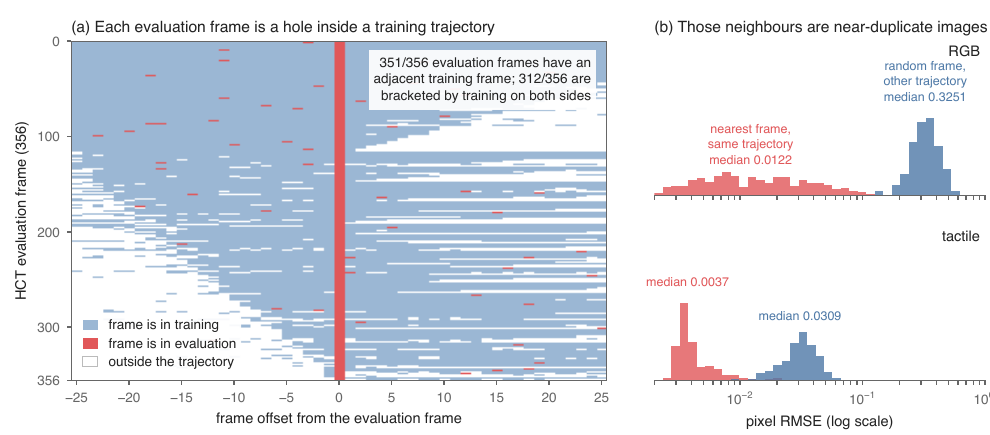}
    \caption{ \textbf{HCT frame sampling leaves neighbouring observations in training.}
    (a) Among the 356 evaluation frames, 351 have an adjacent training frame and 312 have training frames on both sides. Other marks indicate evaluation frames from the same trajectory. (b) The roughly 30\,ms spacing makes adjacent HCT frames nearly identical in RGB and tactile space. This pattern is weaker in SSVTP because neighbouring indices correspond to separate presses.}
    \label{fig:split-provenance}
\end{figure}

\paragraph{HCT shares nearby observations but not identical labels.} HCT is divided by frame across 847 capture trajectories. The 356 evaluation frames come from 279 trajectories that also contribute training data, with an adjacent training frame available for 351 examples (Figure~\ref{fig:split-provenance}). Median RMSE to the adjacent frame is 0.012 in RGB and 0.004 in tactile space, compared with 0.325 and 0.031 for a random frame from another trajectory. Despite this observation similarity, adjacent labels have a Jaccard similarity of only 0.135, no pair is identical, and 17 of 67 evaluation adjectives never appear in training. This training vocabulary gap may also help explain why some reference descriptors in Section~\ref{sec:descriptor-level-failure-modes} are never generated. HCT therefore evaluates description from near duplicate observations rather than direct label recall.

We retain TVL's released split despite its limitations, particularly for HCT. Changing the split would make comparisons with TVL, UniTouch, and the OctoPI variants less consistent because their results and checkpoints use the original split.

\begin{table}
    \centering
    \caption{\textbf{Training and evaluation data used in the study.}}
    \label{tab:data-scope}
    \vspace{-3pt}
    \scriptsize
    \setlength{\tabcolsep}{2.3pt}
    \renewcommand{\arraystretch}{1.12}
    \begin{tabularx}{\linewidth}{@{}lrrp{0.14\linewidth}cccX@{}}
        \toprule
        \textbf{Source} & \textbf{Train} & \textbf{Eval.} & \textbf{Modalities} &
        \multicolumn{3}{c}{\textbf{Training stage}} & \textbf{Train and test split} \\
        \cmidrule(lr){5-7}
        & & & & \makecell{\textbf{Encoder}\\\textbf{alignment}} &
        \makecell{\textbf{Interface}\\\textbf{pretrain}} & \makecell{\textbf{Fine}\\\textbf{tune}} & \\
        \midrule
        HCT~\citep{fu2024tvl} & 38,218 & 356 & RGB, tactile, properties & $\checkmark$ & $\checkmark$ & $\checkmark$ &
        TVL split by frame. Evaluation trajectories overlap training
        (Figure~\ref{fig:split-provenance}). \\
        SSVTP~\citep{kerr2023ssvtp} & 4,086 & 46 & RGB, tactile, captions & $\checkmark$ & $\checkmark$ & $\checkmark$ &
        TVL split by capture identity. No evaluation surface appears in training. \\
        Alpaca-GPT4~\citep{peng2023instruction} & 52,002 & --- & Text & $\times$ & $\times$ & $\checkmark$ &
        Training only. \\
        LLaVA-Instruct~\citep{liu2023llava} & 157,712 & --- & RGB, text & $\times$ & $\times$ & $\checkmark$ &
        Training only. \\
        CC3M~\citep{sharma2018conceptual} & 595,375 & --- & RGB, caption & $\times$ & $partial^{*}$ & $\times$ &
        Training only. \\
        \bottomrule
    \end{tabularx}
    \vspace{1pt}
    \parbox{\linewidth}{\scriptsize $\checkmark$ indicates that a source is used at the stage and
    $\times$ indicates that it is not. $^{*}$CC3M is used only by the pooled prefix reference.}
\end{table}

\raggedbottom
\section{Implementation and Training Details}
\label{sec:implementation}

Table~\ref{tab:training-config} summarizes the main configuration of each training stage. The following paragraphs provide further details on the model design, objectives, data preparation, and inference settings.

\paragraph{Trainable parameters.}
Table~\ref{tab:training-config} summarizes the trainable components in each stage. \textbf{\textit{The tactile encoder LoRA}} adapts the \texttt{qkv} and \texttt{proj} layers of every tactile transformer block. Its rank decreases linearly from 32 to 4 with depth, with $\alpha=32$ and no dropout. Including the trainable patch embedding gives 7.25M parameters. Nano and Super have the same count because the trainable components are identical. Both vision encoder contain 27 blocks of width 1152 and use DeepStack indices ${8,16,24}$. Their mergers project to LM widths of 4096 and 5120 but remain frozen during stage~1 alignment. Interface pretraining further learns two tactile boundary embeddings for \texttt{<|haptic\_start|>} and \texttt{<|haptic\_end|>}, which add $2h$ parameters. \textbf{\textit{The LM LoRA}} uses rank 16 and $\alpha=16$ across the query, key, value, output, gate, up, and down projections of every LM block. The LM norm weights are also trained. Combined with the tactile encoder LoRA, these modules give 51.21M trainable parameters for Nano and 142.14M for Super.
\textbf{\textit{The projector controls}} in Tables~\ref{tab:mllm-results} and~\ref{tab:ablation-map} map the input through one linear projection and three residual SwiGLU blocks with inner width $4h$, followed by a learned query vector. This design contains $dh+36h^2+5h$ parameters. With $d=h$, the count becomes $37h^2+5h$, which gives 620.8M parameters for Nano and 970.0M for Super.

\begin{table}
    \centering
    \caption{\textbf{Training configuration of the three stages.}
    Parameter counts include all trainable parameters in each NativeTouch stage. CLIP aligned
    variants also train an external alignment head for each supervised output during encoder
    alignment. Projector controls instead train a 620.8M parameter projector for Nano or a 970.0M
    parameter projector for Super during interface pretraining.}
    \label{tab:training-config}
    \vspace{-3pt}
    \scriptsize
    \setlength{\tabcolsep}{3.5pt}
    \renewcommand{\arraystretch}{1.15}
    \begin{tabularx}{\linewidth}{@{}>{\raggedright\arraybackslash}p{0.18\linewidth}
        >{\raggedright\arraybackslash}X
        >{\raggedright\arraybackslash}X
        >{\raggedright\arraybackslash}X@{}}
        \toprule
        \textbf{Setting} & \makecell[l]{\textbf{Stage 1}\\\textbf{Encoder alignment}} &
        \makecell[l]{\textbf{Stage 2}\\\textbf{Interface pretraining}} &
        \makecell[l]{\textbf{Stage 3}\\\textbf{Instruction tuning}} \\
        \midrule
        \multicolumn{4}{@{}l}{\textbf{Model updates}} \\
        \addlinespace[1pt]
        Trainable modules &
        Tactile encoder LoRA and patch embedding &
        Tactile encoder LoRA and two tactile boundary embeddings &
        Tactile encoder LoRA, LM LoRA, and LM norm weights \\
        Frozen modules &
        Tactile encoder base, merger projections, and both target encoders &
        Tactile encoder base, merger projections, and LM &
        Tactile encoder base, merger projections, boundary embeddings, and remaining LM weights \\
        \makecell[l]{\# Trainable parameters\\NativeTouch Nano} &
        7.25M & 7.26M & 51.21M \\
        \makecell[l]{\# Trainable parameters\\NativeTouch Super} &
        7.25M & 7.26M & 142.14M \\
        \midrule
        \multicolumn{4}{@{}l}{\textbf{Optimization}} \\
        \addlinespace[1pt]
        Training length & 200 epochs & 150 subepochs ($\approx$3 corpus passes) & 4 epochs \\
        Effective batch size & 256 & 64 & 64 \\
        Peak learning rate & $1.5\times10^{-4}$ & $2.5\times10^{-5}$ & $2.5\times10^{-4}$ \\
        Warmup & 10 epochs & 5 epochs & 1 epoch \\
        Weight decay & 0.05 & 0.05 & 0.02 \\
        Maximum sequence & --- & 198 tokens & 614 tokens \\
        \midrule
        \multicolumn{4}{@{}l}{\textbf{Shared settings and hardware}} \\
        \addlinespace[1pt]
        Optimizer & \multicolumn{3}{>{\raggedright\arraybackslash}p{0.73\linewidth}@{}}{AdamW with $\beta=(0.9,0.95)$} \\
        Learning rate schedule & \multicolumn{3}{>{\raggedright\arraybackslash}p{0.73\linewidth}@{}}{Linear warmup followed by a half cycle cosine decay to zero, stepped per iteration} \\
        Gradient clipping & \multicolumn{3}{>{\raggedright\arraybackslash}p{0.73\linewidth}@{}}{None} \\
        Precision & \multicolumn{3}{>{\raggedright\arraybackslash}p{0.73\linewidth}@{}}{bf16} \\
        Hardware & 1$\times$ A100 40GB & 4$\times$ A100 40GB & 4$\times$ A100 40GB \\
        GPU Hours per task & 10 & 10 & 80 \\
        \bottomrule
    \end{tabularx}
\end{table}

\paragraph{Encoder Alignment objective.} All configurations use $\lambda=1$ and a learned temperature $\tau$ initialized to $0.07$ and shared across supervised levels and targets. Visual and tactile features are averaged across merged patch tokens, while caption features are averaged across nonpadding text tokens. The final output receives weight $w_o=1$, while blocks 8, 16, and 24 each receive weight $0.3$. Thus, the intermediate features provide auxiliary supervision and the final output remains the main alignment target. The final NativeTouch models N4 and S4 in Table~\ref{tab:encoder-results} exclude text alignment, which is used for comparison in the ablations.

\paragraph{Data preprocessing.}
All configurations use the same preprocessing for training and evaluation. Visual inputs are cropped to the contact region with a square of side length $\lceil\sqrt{2}\cdot0.18\cdot\max(W,H)\rceil$, or 489\,px for a $1920\times1080$ frame. The crop is centered for SSVTP and centered horizontally at the top of the frame for HCT. Tactile inputs are padded to a square and rotated by $90^\circ$. We do not subtract the background because background frames are not available for every row. Both inputs are resized to $224\times224$ using bilinear interpolation. Visual inputs use the default visual normalization, while tactile inputs use $\mu=(0.292,0.297,0.291)$ and $\sigma=(0.188,0.195,0.219)$ measured from the tactile frames.

\paragraph{Data augmentation.}
Encoder alignment augments the visual, tactile, and caption inputs. \textit{Visual augmentation} includes a horizontal flip, color jitter with probability 0.8, grayscale with probability 0.2, and Gaussian blur with probability 0.5. The color jitter uses brightness from 0.8 to 1.1, contrast from 0.7 to 1.3, saturation of 0.2, and no hue adjustment. Random resized cropping is not used because the contact crop is already tight. \textit{Tactile augmentation} uses brightness and contrast from 0.9 to 1.1, saturation of 0.2, hue of 0.05, a vertical flip, and a random quarter turn. The flip and rotation preserve the label of the gel imprint, and no blur is applied. \textit{Caption augmentation} draws and shuffles a random nonempty subset of the reference adjectives. All augmentation is disabled during evaluation and the full adjective list is used in a fixed order. Neither language model stage uses augmentation.

\paragraph{Model provenance and inference.}
Table~\ref{tab:model-provenance} lists the released weights and source revisions used for each model family in the encoder and tactile understanding evaluations. For generation,  each public model applies its official preprocessing and the released tactile and visual input paths when available, with temperature 0.1, top-$p$ 0.75, and at most 256 new tokens. SToLa, VitaTouch, VTLA, and OmniVTLA are discussed in Section~\ref{sec:related} but excluded from Table~\ref{tab:mllm-results} because they have no public checkpoints~\citep{cheng2026stola,zong2026vitatouch,zhang2025vtla,cheng2025omnivtla}.

\begin{table}
    \centering
    \caption{\textbf{Model provenance and evaluation details.}
    All systems use their official preprocessing and are evaluated on the same 402 examples.}
    \label{tab:model-provenance}
    \vspace{-3pt}
    \scriptsize
    \setlength{\tabcolsep}{3pt}
    \renewcommand{\arraystretch}{1.10}
    \begin{tabularx}{\linewidth}{@{}p{0.11\linewidth}p{0.11\linewidth}p{0.20\linewidth}p{0.14\linewidth}p{0.16\linewidth}X@{}}
        \toprule
        \textbf{System} & \textbf{Evaluation use} & \textbf{Weights used} &
        \textbf{Base model} & \textbf{Source revision} & \textbf{Evaluation details} \\
        \midrule
        TVL~\citep{fu2024tvl} &
        Encoder, generation, modality &
        \path{tvl_enc_vittiny.pth}, \path{tvl_llama_vittiny.pth} &
        LLaMA-2-7B &
        \path{Max-Fu/tvl} \texttt{f489503d} &
        Uses released joint generations and single modality inference paths. \\

        UniTouch~\citep{yang2024unitouch} &
        Encoder, generation, modality &
        \path{last_new.ckpt}, \path{7B.pth}, KNN index &
        Chinese LLaMA 7B &
        \path{cfeng16/UniTouch} \texttt{15511cc9} &
        Uses x2touch preprocessing. Joint inference averages normalized ImageBind image and tactile features. \\

        AnyTouch~\citep{feng2025anytouch} &
        Encoder &
        \path{checkpoint.pth} &
        CLIP-L/14 &
        \path{GeWu-Lab/AnyTouch} \texttt{9c43a1a6} &
        Uses DIGIT sensor ID 1 and the released single frame path. \\

        AnyTouch~2~\citep{feng2026anytouch2} &
        Encoder &
        \path{checkpoint-4frames.pth} &
        DataComp CLIP-B/16 &
        \path{GeWu-Lab/AnyTouch2} \texttt{82c5677d} &
        Uses DIGIT sensor ID 1 and repeats each input four times. \\

        OctoPI 7B and 13B~\citep{yu2024octopi} &
        Encoder, generation, modality &
        \path{encoder.pt}, \path{project.pt}, released adapters &
        Vicuna 7B and 13B v1.5 &
        \path{clear-nus/octopi} \texttt{b7f0b0b5} &
        Uses released visual and tactile token sequences. Encoder outputs use the frozen OpenAI CLIP-L/14 projection. \\

        OctoPI-1.5 7B~\citep{yu2025octopi15} &
        Encoder, generation, modality &
        \path{tactile_vificlip.pt}, \path{tactile_adapter.pt}, \path{project.pt}, released adapter &
        Qwen2-VL-7B &
        \path{clear-nus/octopi-1.5} \texttt{63291e15} &
        Uses the \path{gelsightmini} prompt because no DIGIT prompt is available. Encoder outputs use the frozen OpenAI CLIP-L/14 projection. \\

        \midrule
        Cosmos3-Nano~\citep{nvidia2026cosmos3} &
        Encoder, generation, modality &
        N0 to N4 checkpoints trained in this work &
        \path{nvidia/Cosmos3-Nano} &
        Official Hugging Face release &
        N0 is frozen. N1 and N2 use CLIP alignment. N3 and N4 use native alignment. NativeTouch-Nano uses N4. \\

        Cosmos3-Super~\citep{nvidia2026cosmos3} &
        Encoder, generation, modality &
        S0 to S4 checkpoints trained in this work &
        \path{nvidia/Cosmos3-Super} &
        Official Hugging Face release &
        S0 is frozen. S1 and S2 use CLIP alignment. S3 and S4 use native alignment. NativeTouch-Super uses S4. \\
        \bottomrule
    \end{tabularx}
\end{table}

\end{document}